\documentclass[10pt,twocolumn,letterpaper]{article}

\usepackage{preprint}
\usepackage{placeins}
\usepackage[sectionbib]{bibunits}

\definecolor{linkblue}{rgb}{0.18,0.42,0.68}
\usepackage[breaklinks,colorlinks,allcolors=linkblue]{hyperref}

\makeatletter
\let\orig@hyper@natanchorstart\hyper@natanchorstart
\let\orig@hyper@natlinkstart\hyper@natlinkstart
\renewcommand{\hyper@natanchorstart}[1]{%
  \orig@hyper@natanchorstart{bu\the\@bibunitauxcnt.#1}%
}
\renewcommand{\hyper@natlinkstart}[1]{%
  \orig@hyper@natlinkstart{bu\the\@bibunitauxcnt.#1}%
}
\makeatother

\title{Alters: Unifying Remote Sensing Generation\\and Dense Prediction via Image Editing}

\author{%
  Ziyu Zhou$^{1}$ \quad
  Zijian Hua$^{2}$ \quad
  Keyan Hu$^{3}$ \quad
  Junzhe Wang$^{1}$ \quad
  Yinhe Liu$^{1,*}$ \quad
  Yanfei Zhong$^{1,*}$\\[3pt]
  {\footnotesize $^{1}$State Key Laboratory of Information Engineering in Surveying, Mapping and Remote Sensing, Wuhan University}\\[-1pt]
  {\footnotesize $^{2}$College of Artificial Intelligence and Automation, Hohai University \quad $^{3}$School of Geosciences and Info-Physics, Central South University}\\[1pt]
  {\footnotesize $^{*}$Corresponding authors.}
}

\hypersetup{
  pdftitle={Alters: Unifying Remote Sensing Generation and Dense Prediction via Image Editing},
  pdfauthor={Ziyu Zhou, Zijian Hua, Keyan Hu, Junzhe Wang, Yinhe Liu, Yanfei Zhong},
  pdfsubject={},
  pdfkeywords={Remote Sensing, Image Editing, Diffusion Models, Image Generation, Semantic Segmentation, Change Detection}
}

\begin{document}

\begin{bibunit}
\maketitle
\begin{abstract}
Recent approaches to remote sensing image generation and dense prediction use separate task-specific models to translate between images and semantic masks. This not only complicates the workflow but also limits knowledge sharing across tasks. Recent studies have shown that image generation and dense prediction can be unified within a conditional diffusion framework. Motivated by this, we propose Alters, which uses a single image editor to recast image generation, semantic segmentation, change generation, and change detection as a unified instruction-guided translation task. To couple the paired translation directions, we introduce Reciprocal Translation Distillation. An exponential moving average teacher reconstructs the original mask from the student's clean image estimate. We further propose a relative anti-copy loss to suppress copying between representations induced by the editor's prior. For joint training, we construct UniGen, comprising 1.83 million image--mask--text instances. Controlled ablations show that the joint training strategy improves the semantic consistency of generated outputs. Across all four tasks, Alters achieves competitive performance against task-specific baselines.
\end{abstract}

\section{Introduction}

Remote sensing (RS) provides observations of the Earth's surface over large areas and at repeated intervals, enabling the characterization of land-cover patterns and the monitoring of changes associated with human activities and natural processes~\cite{li2026perspectives}. Semantic segmentation~\cite{zheng2023farseg++} and change detection~\cite{zhou2025schanger} translate these observations into land-cover and change maps. Image generation aims to synthesize scenes with specified land-cover layouts~\cite{qi2024unigs}, while change generation seeks to produce target imagery reflecting prescribed changes to a source scene~\cite{zheng2024changen2}.

\begin{figure}[t]
\centering
\includegraphics[width=\columnwidth]{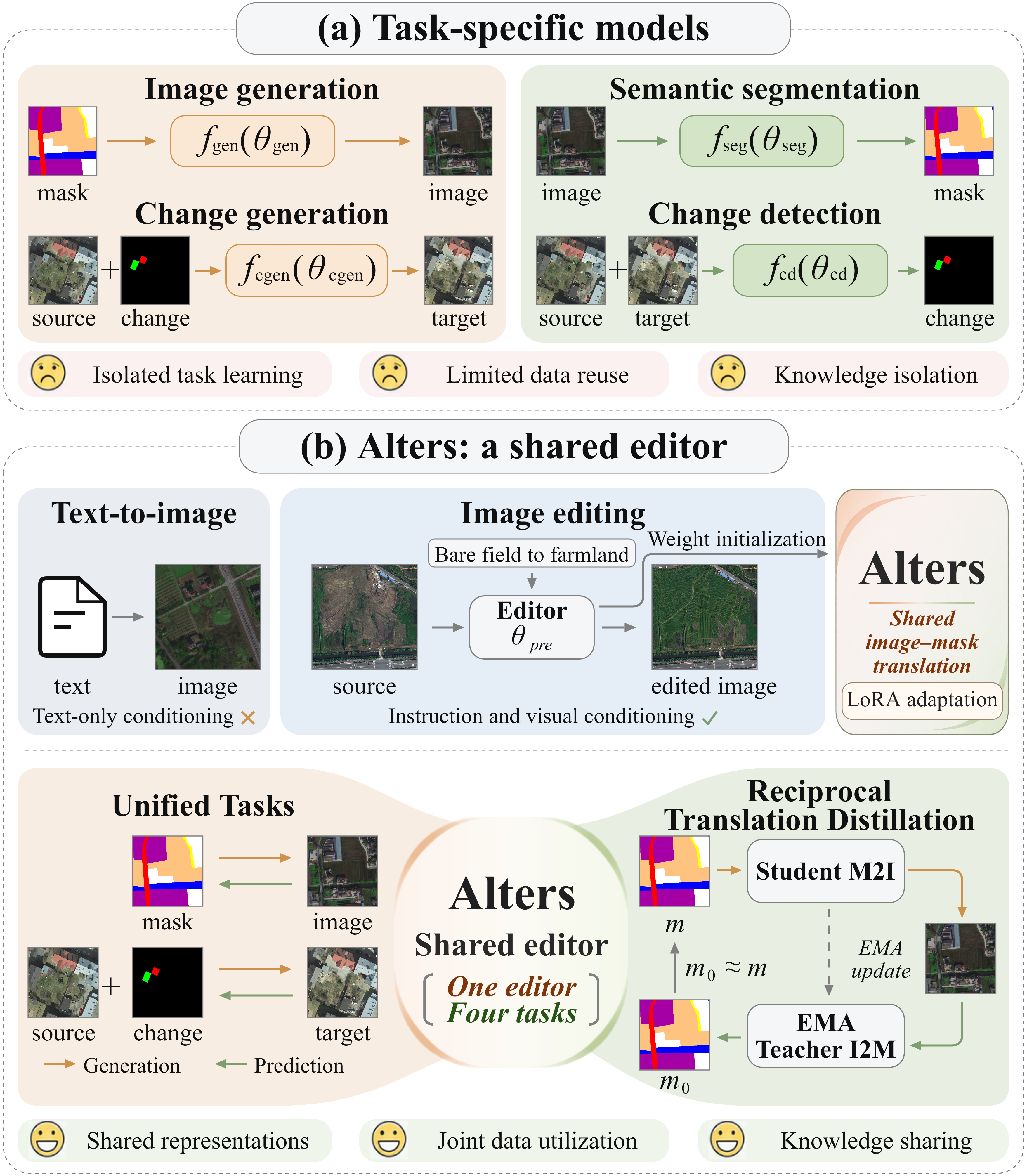}
\caption{Task-specific pipelines versus unified translation between images and masks. (a) Separate models learn isolated mappings. (b) Alters unifies reciprocal translations in a shared editor.}
\label{fig:task_examples}
\end{figure}

Developing separate models for these tasks often involves repeated effort in model adaptation, training, and evaluation. Prior work has addressed image generation and dense prediction with a single conditional diffusion model~\cite{geng2024instructdiffusion}. In remote sensing, shared generative frameworks have also been used to model heterogeneous Earth observation data~\mbox{\cite{jakubik2025terramind,chen2026any2any}}. For the single- and bi-temporal tasks considered here, we initialize a conditional generator from a pretrained image editor, reusing its visual conditioning and instruction-following interface~\cite{labs2025flux,xiao2025omnigen,blackforestlabs2025flux2,wang2026fe2e}. Images and RGB masks share this interface, and the same decoder produces either target representation.

Adapting this editor to image--mask translation introduces two challenges. First, images synthesized from semantic or change masks should preserve the spatial semantics specified by those masks. Shared parameters and per-task objectives do not explicitly enforce this consistency. Second, image-to-mask (I2M) translation suppresses appearance to predict labels, while mask-to-image (M2I) translation synthesizes details absent from the mask. The editor's tendency to preserve appearance can therefore encourage copying of the cross-representation condition.

We propose Appearance and Label Translation via Editing for Remote Sensing (Alters), a single conditional generator for image generation, semantic segmentation, change generation, and change detection (Figure~\ref{fig:task_examples}). Semantic and directional change masks are rendered in RGB using a randomly sampled class palette, allowing images and masks to share an instruction-guided visual interface and output decoder without task-specific heads. Reciprocal Translation Distillation (RTD) uses an exponential moving average (EMA) teacher to construct cycle supervision between inverse translations. A relative anti-copy (AC) loss penalizes predictions that are overly similar to their paired cross-representation conditions. We construct UniGen with 1.83 million image--mask--text task instances from 19 RS sources for joint training. Our contributions are summarized as follows:

\begin{figure*}[t]
\centering
\includegraphics[width=\textwidth]{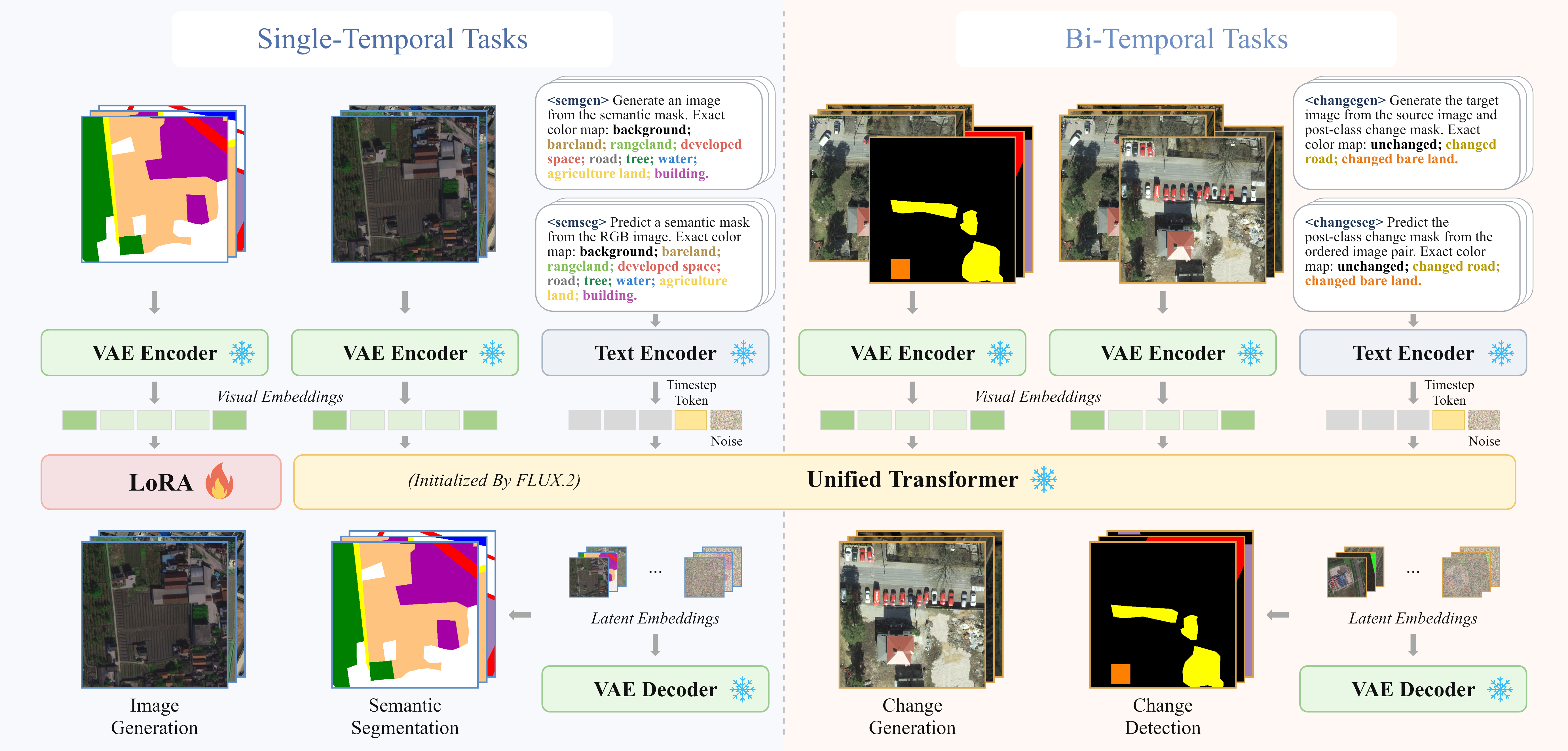}
\caption{Overview of Alters. Four RS tasks share a conditional generation interface with visual inputs and text instructions. The pretrained editor is adapted through low-rank adaptation (LoRA).}
\label{fig:method_overview}
\end{figure*}

\begin{figure*}[t]
\centering
\includegraphics[width=\textwidth]{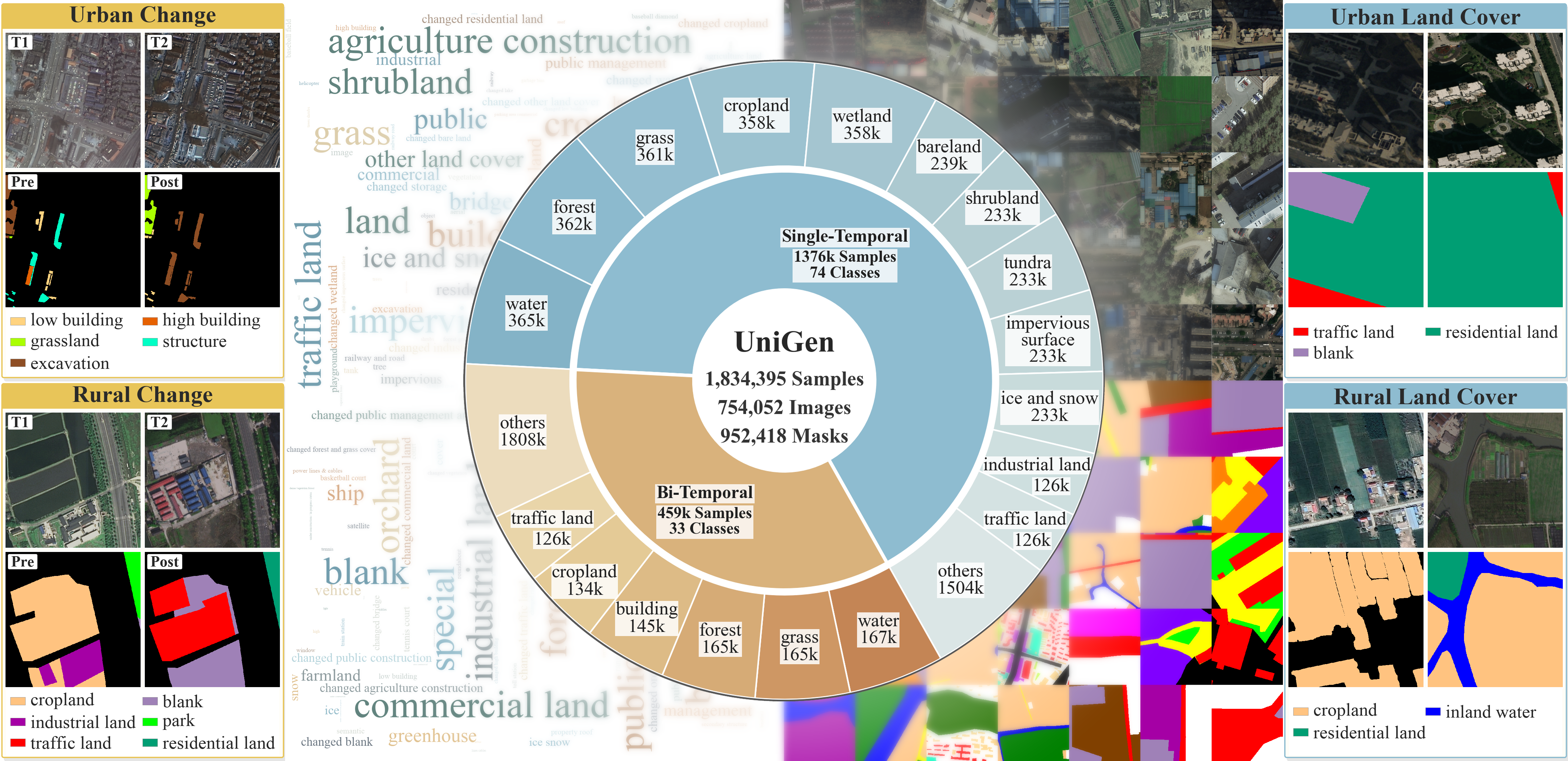}
\caption{Composition of the unified RS corpus used to train Alters. The center reports the numbers of task instances, images, and masks. Ring labels report category-mention counts. Side panels show single- and bi-temporal examples.}
\label{fig:dataset_composition}
\end{figure*}

\begin{itemize}
    \item We adapt a pretrained editor into one conditional generator for image generation, semantic segmentation, change generation, and change detection, using a shared instruction-guided interface and output decoder without task-specific heads.

    \item We introduce RTD to couple inverse translations through EMA-guided semantic reconstruction, together with a relative anti-copy loss that suppresses shortcut copying between images and masks.

    \item Alters is competitive with task-specific baselines across four tasks on seven benchmarks without benchmark-specific fine-tuning, and ablations show that dense prediction supervision improves generation semantics.
\end{itemize}

\section{Related work}

\paragraph{RS Image and Change Generation.}
RS generation includes scene synthesis and change-data synthesis. Scene synthesis uses text and resolution cues~\cite{liu2025text2earth,yu2024metaearth}, spatial and shape constraints~\cite{tang2024crs,ye2025object}, or segmentation-guided sampling~\cite{yang2026task}. Change-data synthesis simulates change events~\cite{zheng2024changen2} or jointly generates post-change images and category-specific masks~\cite{korkmaz2026rcd}. Beyond synthesis and data construction, we jointly learn generation and dense prediction to improve semantic consistency during generation.

\paragraph{RS Segmentation and Change Detection.}
Supervised RS methods fuse pretrained features and transfer knowledge~\cite{ye2025ovrsiss,li2026rsktseg}. Without additional segmentation labels, methods refine spatial features~\cite{li2025segearth}, combine change localization with category identification~\cite{li2026dynamicearth}, or retrieve diffusion-generated prototypes~\cite{guo2026opendpr}. RSUniVLM encodes masks as semantic descriptors, unifying segmentation and change detection through text generation~\cite{liu2024rsunivlm}. Alters uses RGB masks to unify generation and dense prediction, achieving competitive segmentation and change detection results.

\paragraph{Unified Generative Models.}
InstructDiffusion uses instruction-conditioned RGB outputs for editing and perception~\cite{geng2024instructdiffusion}. UniGS jointly denoises separate image and entity-colormap latents~\cite{qi2024unigs}. TerraMind uses generative pretraining on optical imagery, SAR, and land-cover maps for cross-modal synthesis and downstream adaptation, while native land-cover generation follows its pretraining taxonomy~\cite{jakubik2025terramind}. Any2Any translates RGB, SAR, NIR, PAN, and multispectral data using modality-specific variational autoencoders (VAEs) and shared latent diffusion~\cite{chen2026any2any}. Both focus on cross-modal RS modeling. Alters initializes a conditional generator from a pretrained editor~\cite{labs2025flux,xiao2025omnigen} for single- and bi-temporal generation and dense prediction. Our RGB image--mask interface uses task instructions to specify class sets and color mappings for more flexible translation across label definitions.

\section{Method}
\label{sec:method}

\subsection{Unified visual semantic translation}
We formulate RS dense prediction as translation from imagery to spatial label maps. Rendering the labels as RGB masks allows prediction and mask-conditioned image synthesis to share an image-to-image formulation. Image editors combine input-image understanding with generative capabilities, while prior work on dense geometry estimation shows that their structural priors support adaptation to dense prediction~\cite{wang2026fe2e}. We therefore initialize a shared conditional generator from a pretrained editor for joint translation between RS imagery and semantic or change masks.

For each task, $\mathbf{Y}$ denotes the prediction target and $c$ the encoded conditioning context formed from the ordered visual inputs and instruction. Each visual input and target is either an RS image or a mask rendered in RGB, allowing the same model to operate without task-specific architectures or output heads.

We distinguish the discrete semantics of a mask from its visual encoding. Let $\mathbf{I}_t\in[0,1]^{H\times W\times3}$ denote an RS image at time $t$, and let $\mathbf{S}_t\in\{0,\ldots,K-1\}^{H\times W}$ denote its semantic or object label map, where $K$ is the number of valid classes for the current instance. Given a color palette $\pi$ randomly sampled for each training instance, we render the label map into RGB space as
\begin{equation}
\mathbf{M}_t=\mathcal{R}_{\pi}(\mathbf{S}_t)
\in[0,1]^{H\times W\times3},
\label{eq:mask-rendering}
\end{equation}
where $\mathcal{R}_{\pi}$ replaces each discrete label with its assigned RGB color.

For a bi-temporal scene, $t\in\{0,1\}$ denotes the target temporal side specified by the current task, and $\bar{t}=1-t$ denotes the other side. We use $\Delta\mathbf{S}_t$ for the directional change labels at the target time. Unchanged pixels receive the unchanged label, whereas changed pixels record the semantic class observed at time $t$. Its RGB representation is $\Delta\mathbf{M}_t=\mathcal{R}_{\pi}(\Delta\mathbf{S}_t)$. Thus, $t=0$ and $t=1$ correspond to the pre-class and post-class change masks, respectively. We denote the text instructions for segmentation, generation, change detection, and change generation by $p_{\mathrm{seg}}$, $p_{\mathrm{gen}}$, $p_{\mathrm{cseg}}$, and $p_{\mathrm{cgen}}$. The four task directions are
\begin{equation}
\begin{array}{ll}
\mathrm{I2M}: &
(\mathbf{I}_t,p_{\mathrm{seg}})
\rightarrow \mathbf{M}_t, \\[2pt]
\mathrm{M2I}: &
(\mathbf{M}_t,p_{\mathrm{gen}})
\rightarrow \mathbf{I}_t, \\[2pt]
\mathrm{Change\ I2M}: &
(\mathbf{I}_t,\mathbf{I}_{\bar{t}},p_{\mathrm{cseg}})
\rightarrow \Delta\mathbf{M}_t, \\[2pt]
\mathrm{Change\ M2I}: &
(\mathbf{I}_{\bar{t}},\Delta\mathbf{M}_t,p_{\mathrm{cgen}})
\rightarrow \mathbf{I}_t.
\end{array}
\label{eq:task-formulation}
\end{equation}

Figure~\ref{fig:method_overview} summarizes this shared interface. We further use $\mathbf{A}$ for the paired condition from the other representation: $\mathbf{A}=\mathbf{I}_t$ for a mask target, and $\mathbf{A}=\mathbf{M}_t$ or $\Delta\mathbf{M}_t$ for an image target. In bi-temporal tasks, $\mathbf{I}_{\bar t}$ remains an auxiliary condition. The instruction specifies the translation direction, while the input order identifies the visual roles. At inference, each predicted color is mapped to the nearest palette entry to recover discrete labels.

All four task directions share the same conditional flow matching objective. Let $\mathbf{z}_0=\mathcal{E}(\mathbf{Y})$ denote the clean VAE latent of the prediction target, and let $\epsilon\sim\mathcal{N}(\mathbf{0},\mathbf{I})$. We define the linear flow path and target velocity as
\begin{equation}
\mathbf{z}_{s}=(1-s)\mathbf{z}_{0}+s\epsilon,
\qquad
\mathbf{v}^{*}=\epsilon-\mathbf{z}_{0},
\label{eq:flow-path}
\end{equation}
where $s=0$ corresponds to a clean target and $s=1$ to pure Gaussian noise. The shared flow matching objective is
\begin{equation}
\mathcal{L}_{\mathrm{FM}}=
\mathbb{E}\!\left[
\left\|\mathbf{v}^{*}-
v_{\theta}(\mathbf{z}_{s},s;c)
\right\|_2^2\right].
\label{eq:flow-matching}
\end{equation}
The corresponding clean target estimate is
\begin{equation}
\hat{\mathbf{z}}_0
=\mathbf{z}_{s}-s\,v_{\theta}(\mathbf{z}_{s},s;c).
\label{eq:clean-estimate}
\end{equation}
The timestep $s$ is sampled from $q_{\mathrm{img}}$ for image targets and $q_{\mathrm{mask}}$ for mask targets. These implementation schedules are specified in the experimental setup and supplementary material.

\begin{table*}[t]
\caption{Quantitative comparison of image quality at $512\times512$. Bold indicates the best result for each metric within each dataset.}
\label{tab:generation-comparison}
\centering
\footnotesize
\setlength{\tabcolsep}{2pt}
\begin{tabular}{@{}llcccccc@{}}
\toprule
& & \multicolumn{2}{c}{Distribution metrics} & \multicolumn{3}{c}{Paired metrics} & Semantic \\
\cmidrule(lr){3-4}\cmidrule(lr){5-7}\cmidrule(lr){8-8}
Method & Condition & $\mathrm{FDr}^{6}\downarrow$ & $\mathrm{FD}_{\mathrm{Sat}}\downarrow$ & PSNR$\uparrow$ & SSIM$\uparrow$ & LPIPS$\downarrow$ & $\mathrm{mIoU}_{\mathrm{Gen}}\uparrow$ \\
\midrule
\multicolumn{8}{@{}l}{\textbf{Single-Temporal Generation (LoveDA)}} \\
\multicolumn{8}{@{}l}{\textit{In-domain baselines}} \\
EarthSynth~\cite{pan2025earthsynth} & Mask + Text & 3.89 & 11.17 & 10.09 & 0.144 & 0.733 & 7.52 \\
SyntheticGen~\cite{wijenayake2026syntheticgen} & Mask & 3.07 & 7.26 & 12.66 & 0.199 & 0.660 & 30.37 \\
\multicolumn{8}{@{}l}{\textit{Out-of-domain baselines}} \\
CRS-Diff~\cite{tang2024crs} & Mask + Text & 3.45 & 7.39 & 10.62 & 0.218 & 0.682 & 7.78 \\
TISynth~\cite{dong2026tisynth} & Mask + Text + Reference Image & 3.57 & 10.94 & 11.94 & 0.255 & 0.700 & 8.70 \\
Seg2Any~\cite{li2025seg2any} & Mask + Text & 3.55 & 11.97 & 12.16 & 0.215 & 0.717 & 22.18 \\
HySCDG~\cite{benidir2025hyscdg} & Mask + Text & 3.97 & 9.15 & 11.34 & 0.241 & 0.666 & 23.69 \\
SemanticDraw~\cite{lee2025semanticdraw} & Mask + Text & 6.81 & 17.03 & 7.98 & 0.194 & 0.797 & 10.76 \\
MultiDiffusion~\cite{bartal2023multidiffusion} & Mask + Text & 4.40 & 9.69 & \textbf{12.88} & 0.216 & 0.768 & 15.81 \\
FreestyleNet~\cite{xue2023freestylenet} & Mask + Text & 3.30 & 9.47 & 11.26 & 0.147 & 0.697 & 10.37 \\
\midrule
Alters & Mask + Text & \textbf{1.85} & \textbf{4.27} & 11.83 & \textbf{0.257} & \textbf{0.651} & \textbf{49.94} \\
\midrule
\multicolumn{8}{@{}l}{\textbf{Bi-Temporal Change Generation (SECOND)}} \\
\multicolumn{8}{@{}l}{\textit{In-domain baselines}} \\
RCDGen~\cite{korkmaz2026rcd} & Source Image + 1 class Text & 7.29 & 2.24 & 11.41 & 0.277 & 0.624 & 5.25 \\
ControlNet~\cite{zhang2023adding} & Source Image + Change Mask + Text & 15.54 & 6.71 & 13.87 & 0.323 & 0.637 & 18.71 \\
DiT-B~\cite{peebles2023scalable} & Source Image + Change Mask & 48.58 & 10.96 & \textbf{14.80} & \textbf{0.325} & 0.632 & 12.17 \\
ChangeDiff~\cite{zang2025changediff} & Change Mask + Text & 6.10 & 2.17 & 11.10 & 0.202 & 0.664 & 13.24 \\
\multicolumn{8}{@{}l}{\textit{Out-of-domain baseline}} \\
AnySD~\cite{yu2025anyedit} & Source Image + Change Mask + Text & \textbf{4.20} & \textbf{0.54} & 13.34 & 0.269 & \textbf{0.525} & 0.99 \\
\midrule
Alters & Source Image + Change Mask + Text & 6.88 & 1.97 & 12.47 & 0.246 & 0.615 & \textbf{28.11} \\
\bottomrule
\end{tabular}

\end{table*}

\subsection{Reciprocal translation distillation}
Sharing parameters across conditional tasks does not ensure that a prediction supports the paired inverse. Following cycle consistency~\cite{zhu2017unpaired}, RTD conditions an EMA teacher on the student's clean estimate $\hat{\mathbf{z}}_0$ to reconstruct the paired anchor $\mathbf{z}_0^{A}=\mathcal{E}(\mathbf{A})$ from its perturbed latent under the inverse task.
Alters adopts the mask--image--mask (MIM) cycle, reconstructing semantic or directional change masks through M2I followed by I2M. For bi-temporal tasks, $\mathbf{I}_{\bar t}$ is retained as an auxiliary condition for the paired inverse task.

\begin{figure}[t]
\centering
\includegraphics[width=\columnwidth]{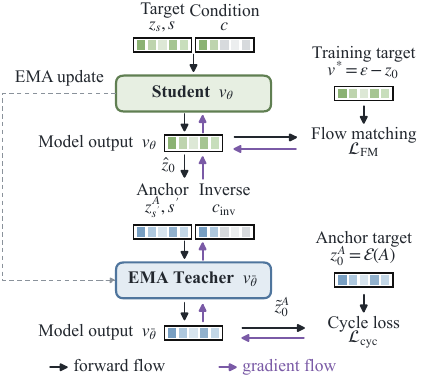}
\caption{Overview of RTD. The student clean estimate conditions the paired inverse task, and the EMA teacher reconstructs the paired representation.}
\label{fig:ema-cycle-teacher}
\end{figure}

Let $\theta$ denote the student's trainable Transformer parameters and $\bar{\theta}$ their EMA copy. After each optimizer update, the teacher is updated without gradients as
\begin{equation}
\bar{\theta} \leftarrow \beta\bar{\theta}+(1-\beta)\theta,
\label{eq:ema-teacher}
\end{equation}
where $\beta\in[0,1)$ is the EMA decay. The frozen VAE and text encoder are shared, while $\bar{\theta}$ is used only for the teacher forward pass.

For the teacher branch, $s'$ and $\epsilon'$ are sampled independently of each other and of the student draws. We sample $s'$ from $q_{\mathrm{img}}$ for image anchors or $q_{\mathrm{mask}}$ for mask anchors, and construct the perturbed anchor (Figure~\ref{fig:ema-cycle-teacher}) as
\begin{equation}
\mathbf{z}^{A}_{s'}=(1-s')\mathbf{z}^{A}_{0}
+s'\epsilon',
\qquad
\epsilon'\sim\mathcal{N}(\mathbf{0},\mathbf{I}),
\label{eq:cycle-anchor-path}
\end{equation}
Let $c_{\mathrm{inv}}$ denote the encoded inverse task context formed from $\hat{\mathbf{z}}_0$, the paired inverse instruction, and $\mathbf{I}_{\bar t}$ for a bi-temporal task. The EMA teacher reconstructs the clean paired representation as
\begin{equation}
\tilde{\mathbf{z}}^{A}_{0}
=\mathbf{z}^{A}_{s'}-s'v_{\bar{\theta}}
\left(
\mathbf{z}^{A}_{s'},s';c_{\mathrm{inv}}
\right).
\label{eq:cycle-anchor-reconstruction}
\end{equation}
The RTD objective is
\begin{equation}
\mathcal{L}_{\mathrm{cyc}}
=\mathbb{E}
\left[
\left\|\tilde{\mathbf{z}}^{A}_{0}
-\mathbf{z}^{A}_{0}\right\|_2^2
\right],
\label{eq:cycle-teacher}
\end{equation}
The EMA teacher parameters are not updated by backpropagation, while its forward pass remains differentiable with respect to $\hat{\mathbf{z}}_0$, allowing the cycle loss to update the student.

\subsection{Relative anti-copy loss}
The preservation prior of an image editor can become a shortcut in visual semantic translation. In conventional editing, copying unchanged source content is desirable. In I2M or M2I translation, however, directly reproducing the visual appearance of the condition yields an invalid target representation.

We introduce a relative anti-copy loss in latent space by comparing the predicted target with $\mathbf{A}$, its paired condition from the other representation. Let $i$ index paired samples and $j$ index spatial latent locations. We compute
\begin{equation}
\begin{array}{l}
r_{i,j}^{\mathrm{pred}}=\cos(\hat{\mathbf{z}}_{0,i,j},\mathbf{z}^{A}_{0,i,j}), \qquad
r_{i,j}^{\mathrm{gt}}=\cos(\mathbf{z}_{0,i,j},\mathbf{z}^{A}_{0,i,j}), \\
\mathcal{L}_{\mathrm{ac}}=\displaystyle\frac{1}{|\Omega|}
\sum_{(i,j)\in\Omega}\left[\max\left(0,
r_{i,j}^{\mathrm{pred}}-r_{i,j}^{\mathrm{gt}}\right)\right]^2,
\end{array}
\label{eq:anti-copy}
\end{equation}
Here, $\Omega$ indexes all spatial latent locations across paired samples from different representations. Using the true image--mask similarity $r_{i,j}^{\mathrm{gt}}$ as the reference, the loss penalizes only excess predicted similarity.

The complete objective is
\begin{equation}
\mathcal{L}
=\mathcal{L}_{\mathrm{FM}}
+\lambda_{\mathrm{cyc}}\mathcal{L}_{\mathrm{cyc}}
+\lambda_{\mathrm{ac}}\mathcal{L}_{\mathrm{ac}},
\label{eq:full-objective}
\end{equation}
where $\lambda_{\mathrm{cyc}}$ and $\lambda_{\mathrm{ac}}$ weight cycle supervision and the relative anti-copy loss, respectively.

\setcounter{dbltopnumber}{2}
\begin{figure*}[!t]
\centering

  \includegraphics[width=\textwidth]{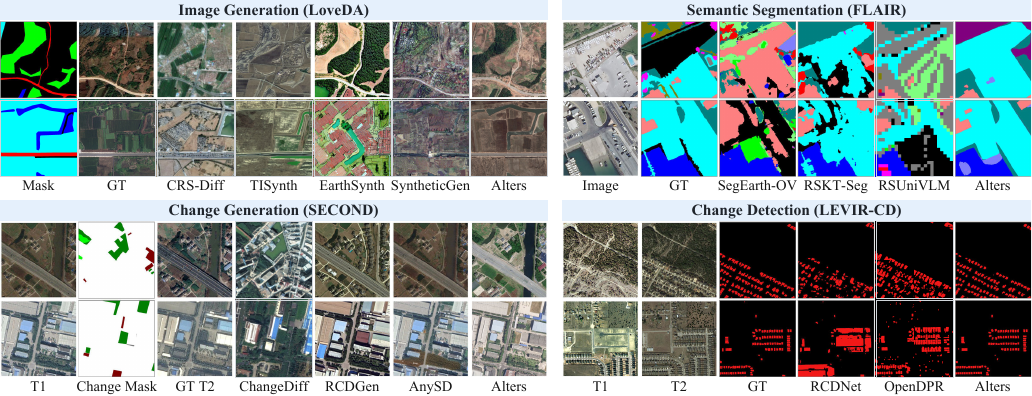}

\setlength{\abovecaptionskip}{3pt}
\caption{Qualitative comparison of Alters with baseline methods across four RS tasks.}
\label{fig:downstream-visualization}
\end{figure*}

\begin{table*}[t]
\caption{Quantitative comparison of zero-shot semantic segmentation and change detection across remote sensing benchmarks. Bold indicates the best result for each metric within each dataset.}
\label{tab:ov-dense-comparison}
\centering
\footnotesize
\setlength{\tabcolsep}{1.2pt}
\renewcommand{\arraystretch}{0.95}
\begin{tabular}{@{}lcccccccccc|cccc@{}}
\toprule
& \multicolumn{2}{c}{LoveDA} & \multicolumn{2}{c}{FLAIR} & \multicolumn{2}{c}{UAVid} & \multicolumn{2}{c}{xBD-pre} & \multicolumn{2}{c|}{CHN6-CUG} & \multicolumn{2}{c}{LEVIR-CD} & \multicolumn{2}{c}{SECOND} \\
\cmidrule(lr){2-3}\cmidrule(lr){4-5}\cmidrule(lr){6-7}\cmidrule(lr){8-9}\cmidrule(lr){10-11}\cmidrule(lr){12-13}\cmidrule(lr){14-15}
Method & mIoU & WFm & mIoU & WFm & mIoU & WFm & IoU & WFm & IoU & WFm & $\mathrm{IoU}_{c}$ & WFm & $\mathrm{mIoU}_{c}$ & WFm \\
\midrule
\multicolumn{15}{@{}l}{\textit{Segmentation baselines}} \\
VIP~\cite{zhu2026vip} & 27.78 & 7.74 & 15.75 & 12.21 & 23.58 & 2.96 & 33.36 & 8.40 & 20.39 & 4.31 & -- & -- & -- & -- \\
SegEarth-OV~\cite{li2025segearth} & 36.88 & 10.90 & 17.87 & 23.69 & \textbf{31.17} & 11.52 & 36.42 & 15.88 & 35.50 & 17.11 & -- & -- & -- & -- \\
GSNet~\cite{ye2025ovrsiss} & -- & -- & 19.99 & 19.67 & 27.69 & 10.76 & 55.61 & 37.32 & 21.07 & 8.01 & -- & -- & -- & -- \\
RSKT-Seg~\cite{li2026rsktseg} & 33.58 & 7.76 & \textbf{26.33} & \textbf{24.20} & 23.88 & 5.78 & 28.76 & 5.55 & 24.55 & 5.92 & -- & -- & -- & -- \\
\midrule
\multicolumn{15}{@{}l}{\textit{Change detection baselines}} \\
DynamicEarth~\cite{li2026dynamicearth} & -- & -- & -- & -- & -- & -- & -- & -- & -- & -- & 34.83 & 24.60 & 23.42 & 21.40 \\
OpenDPR~\cite{guo2026opendpr} & -- & -- & -- & -- & -- & -- & -- & -- & -- & -- & 38.60 & 27.27 & \textbf{28.25} & 20.81 \\
RCDNet~\cite{korkmaz2026rcd} & -- & -- & -- & -- & -- & -- & -- & -- & -- & -- & 46.03 & 28.45 & -- & -- \\
\midrule
\multicolumn{15}{@{}l}{\textit{Unified models}} \\
RSUniVLM~\cite{liu2024rsunivlm} & -- & -- & 18.94 & 15.06 & -- & -- & 27.25 & 12.15 & 31.05 & 9.85 & -- & -- & 9.49 & 7.98 \\
Alters & \textbf{37.16} & \textbf{17.17} & 24.90 & 24.07 & 30.00 & \textbf{19.70} & \textbf{67.96} & \textbf{45.57} & \textbf{55.23} & \textbf{32.57} & \textbf{77.78} & \textbf{65.36} & 17.57 & \textbf{28.59} \\
\bottomrule
\end{tabular}

\end{table*}

\subsection{Training data construction pipeline}
\label{sec:unigen-dataset}

To support joint training across generation and dense prediction, we construct UniGen by converting heterogeneous RS annotations into a common image--mask--text format. UniGen integrates 19 RS datasets covering multi-class land cover segmentation, single-class object extraction, binary building change detection, and semantic change detection. We normalize each source into single- or bi-temporal image--mask records while preserving its label semantics and temporal direction. For binary building change detection datasets such as S2Looking, new and demolished regions are encoded as changed building or changed other land cover according to whether a building is present at the corresponding time point, yielding directional change masks~\cite{shen2021s2looking}.

Following the task definitions in Section~3.1, we expand each single- or bi-temporal record into the applicable training tasks and construct RGB masks with standardized instructions. These instructions specify the translation direction, ordered input roles, and class-to-color mappings. This yields 1.83 million image--mask--text task instances (Figure~\ref{fig:dataset_composition}). Full source details are provided in the supplementary material.

\begin{table*}[t]
\caption{Quantitative comparison of ablation study results on LoveDA and SECOND. All variants are evaluated at $256\times256$.}
\label{tab:ema-cycle-ablation}
\centering
\footnotesize
\setlength{\tabcolsep}{1.9pt}
\begin{tabular}{@{}lcccccccccccc@{}}
\toprule
& \multicolumn{2}{c}{Training targets} & RTD & & \multicolumn{4}{c}{Single-Temporal Tasks (LoveDA)} & \multicolumn{4}{c}{Bi-Temporal Tasks (SECOND)} \\
\cmidrule(lr){2-3}\cmidrule(lr){4-4}\cmidrule(lr){6-9}\cmidrule(lr){10-13}
Variant & Image & Mask & Direction & AC & $\mathrm{FDr}^{6}\downarrow$ & $\mathrm{FD}_{\mathrm{Sat}}\downarrow$ & $\mathrm{mIoU}_{\mathrm{Gen}}\uparrow$ & mIoU$\uparrow$ & $\mathrm{FDr}^{6}\downarrow$ & $\mathrm{FD}_{\mathrm{Sat}}\downarrow$ & $\mathrm{mIoU}_{\mathrm{Gen}}\uparrow$ & $\mathrm{mIoU}_{c}\uparrow$ \\
\midrule
Seg-only & -- & $\checkmark$ & -- & -- & -- & -- & -- & 35.31 & -- & -- & -- & 17.43 \\
Gen-only & $\checkmark$ & -- & -- & -- & 1.77 & \textbf{2.96} & 17.71 & -- & \textbf{5.18} & \textbf{1.02} & 8.05 & -- \\
Joint & $\checkmark$ & $\checkmark$ & -- & -- & 1.86 & 4.45 & 28.79 & 33.36 & 6.55 & 1.30 & 17.89 & 18.92 \\
\midrule
Joint + AC & $\checkmark$ & $\checkmark$ & -- & $\checkmark$ & 2.22 & 3.45 & 30.54 & 33.45 & 6.19 & 1.51 & 18.25 & 11.66 \\
Joint + RTD & $\checkmark$ & $\checkmark$ & IMI & -- & 2.39 & 4.36 & 22.12 & 31.25 & 6.58 & 1.71 & 16.69 & 15.98 \\
Joint + RTD & $\checkmark$ & $\checkmark$ & MIM & -- & 2.23 & 3.35 & \textbf{36.65} & 33.88 & 5.94 & 1.64 & 18.04 & 17.83 \\
Joint + RTD & $\checkmark$ & $\checkmark$ & IMI+MIM & -- & 2.31 & 4.56 & 24.55 & 31.62 & 6.82 & 1.57 & 16.48 & 16.11 \\
Alters & $\checkmark$ & $\checkmark$ & MIM & $\checkmark$ & \textbf{1.72} & 2.99 & 33.51 & \textbf{36.44} & 5.71 & 1.09 & \textbf{19.48} & \textbf{20.96} \\
\bottomrule
\end{tabular}

\end{table*}

\begin{table*}[!t]
\caption{Quantitative comparison of pretrained models under joint adaptation. T2I denotes text-to-image generation. Bold indicates the best result for each metric within each dataset.}
\label{tab:joint20k-models}
\centering
\footnotesize
\setlength{\tabcolsep}{6pt}
\newsavebox{\jointtwentystylebox}
\begin{lrbox}{\jointtwentystylebox}
\begin{tabular}{@{}lcccccccc@{}}
\toprule
& \multicolumn{2}{c}{Native tasks} & \multicolumn{3}{c}{Single-Temporal Tasks (LoveDA)} & \multicolumn{3}{c}{Bi-Temporal Tasks (SECOND)} \\
\cmidrule(lr){2-3}\cmidrule(lr){4-6}\cmidrule(lr){7-9}
Model & T2I & Edit & $\mathrm{FDr}^{6}\downarrow$ & $\mathrm{mIoU}_{\mathrm{Gen}}\uparrow$ & mIoU$\uparrow$ & $\mathrm{FDr}^{6}\downarrow$ & $\mathrm{mIoU}_{\mathrm{Gen}}\uparrow$ & $\mathrm{mIoU}_{c}\uparrow$ \\
\midrule
SD3-Medium~\cite{esser2024sd3} & $\checkmark$ & -- & 1.94 & 22.10 & 9.04 & 18.36 & 6.91 & 2.57 \\
SD3-UltraEdit~\cite{zhao2024ultraedit} & -- & $\checkmark$ & 2.58 & 19.55 & 15.10 & 14.81 & 8.66 & 5.21 \\
LongCat Dev~\cite{meituan2025longcatimage} & $\checkmark$ & -- & 2.48 & 19.25 & 17.21 & 31.49 & 9.90 & 4.66 \\
LongCat Edit~\cite{meituan2025longcatimage} & -- & $\checkmark$ & 2.23 & 19.83 & 30.09 & 14.48 & 12.62 & 9.47 \\
OmniGen1~\cite{xiao2025omnigen} & $\checkmark$ & $\checkmark$ & 1.87 & 15.60 & 27.75 & 10.00 & 8.26 & 12.06 \\
FLUX.2~\cite{blackforestlabs2025flux2} & $\checkmark$ & $\checkmark$ & \textbf{1.08} & \textbf{27.23} & \textbf{33.63} & \textbf{4.11} & \textbf{21.72} & \textbf{17.62} \\
\bottomrule
\end{tabular}
\end{lrbox}
\usebox{\jointtwentystylebox}
\end{table*}

\section{Experiments}
\label{sec:experiments}

\paragraph{Experimental setup.}
We evaluate image generation on LoveDA~\cite{wang2021loveda} and change generation on SECOND~\cite{yang2020second}. Semantic segmentation is evaluated on LoveDA, FLAIR~\cite{garioud2022flair1}, UAVid~\cite{lyu2020uavid}, xBD-pre~\cite{gupta2019xbd}, and CHN6-CUG~\cite{zhu2021chn6}. Change detection is evaluated on LEVIR-CD~\cite{chen2020levircd} and SECOND. None of these evaluation benchmarks is included in UniGen. For Alters, these experiments assess transfer across datasets under each benchmark's prescribed label set.

The model is initialized from FLUX.2 Klein Base 4B~\cite{blackforestlabs2025flux2}, uses a frozen Qwen3-4B text encoder~\cite{yang2025qwen3}, and is adapted with rank-128 LoRA~\cite{hu2022lora}. We train the ablation models for 300K steps at $256\times256$, then continue training the final model for another 300K steps at $512\times512$. During training, image generation, change generation, semantic segmentation, and change detection are sampled at a $3{:}3{:}1{:}1$ ratio. Training uses random RGB palettes. Following GenMask~\cite{yang2026genmask}, we use logit-normal and long-tailed timestep schedules for image and mask targets, respectively. The final configuration combines RTD using MIM with regularization against copying. Image inference uses 50 steps, while mask inference uses 1 step. Generation is evaluated with $\mathrm{FDr}^{6}$~\cite{yang2026fdloss}, satellite-pretrained DINOv3~\cite{simeoni2025dinov3} distance ($\mathrm{FD}_{\mathrm{Sat}}$), PSNR, SSIM, LPIPS, and $\mathrm{mIoU}_{\mathrm{Gen}}$. Generation $\mathrm{mIoU}_{\mathrm{Gen}}$ measures semantic consistency with frozen evaluators trained on each target dataset. Both semantic evaluators use ConvNeXt-Small DINOv3 backbones and are trained only on real images from the corresponding benchmark. LoveDA labels are predicted from generated images, while SECOND change labels are predicted from source and generated target images. Predictions are compared with the conditioning masks. The frozen evaluators achieve real-image reference mIoUs of $52.77\%$ on LoveDA and $38.56\%$ over changed classes on SECOND. Direct mask prediction uses IoU or mIoU. For Alters on SECOND, $\mathrm{mIoU}_{c}$ merges both temporal predictions by union and averages IoU over six change categories, following DynamicEarth~\cite{li2026dynamicearth}. We also report boundary weighted F-measure (WFm) with a 3-pixel setting~\cite{wang2026idgbr}. Dataset protocols, optimization and loss settings, evaluator construction, and complete metric definitions are provided in the supplementary material. Representative qualitative results across the four evaluated tasks are shown in Figure~\ref{fig:downstream-visualization}.

\setcounter{dbltopnumber}{2}
\subsection{Generation comparison}

\paragraph{Image generation.}
Alters achieves the best results on five of the six generation metrics on LoveDA (Table~\ref{tab:generation-comparison}). In particular, its $\mathrm{mIoU}_{\mathrm{Gen}}$ reaches 49.94, exceeding SyntheticGen by 19.57 points and indicating stronger semantic agreement with the conditioning masks. Alters also obtains the lowest $\mathrm{FDr}^{6}$ and $\mathrm{FD}_{\mathrm{Sat}}$ and the best SSIM and LPIPS, while MultiDiffusion achieves the highest PSNR.

\paragraph{Change generation.}
Alters achieves the highest $\mathrm{mIoU}_{\mathrm{Gen}}$ on SECOND, reaching 28.11 and exceeding ControlNet by 9.40 points (Table~\ref{tab:generation-comparison}). DiT-B leads in PSNR and SSIM. AnySD leads in distribution metrics and LPIPS, but its generation mIoU is only 0.99. The examples in Figure~\ref{fig:downstream-visualization} show that AnySD can retain source content in regions where the conditioning mask specifies a change, whereas Alters synthesizes more mask-consistent target scenes. Change generation therefore requires assessing both visual quality and whether the specified land-cover changes are realized.

\subsection{Dense prediction comparison}

\paragraph{Semantic segmentation.}
Alters leads most segmentation metrics in Table~\ref{tab:ov-dense-comparison}, with particular strength in delineating land-cover boundaries. In building and road extraction, region IoU exceeds the strongest baselines by 12.35 and 19.73 points, respectively, with the best boundary WFm on both datasets. Alters also obtains the best boundary WFm on LoveDA and UAVid. However, its mIoU on UAVid and FLAIR remains below the best baselines despite strong boundary scores, suggesting that semantic category recognition still needs improvement.

\paragraph{Change detection.}
Alters obtains the best region and boundary scores on LEVIR-CD (Table~\ref{tab:ov-dense-comparison}), improving $\mathrm{IoU}_{c}$ over RCDNet by 31.75 points. On SECOND, Alters also achieves the highest boundary WFm but struggles to recognize changes involving trees, low vegetation, and water, with semantic change $\mathrm{mIoU}_{c}$ trailing DynamicEarth and OpenDPR.

\subsection{Ablation studies}

\setcounter{dbltopnumber}{2}

\begin{figure*}[t]
\centering
\includegraphics[width=\textwidth]{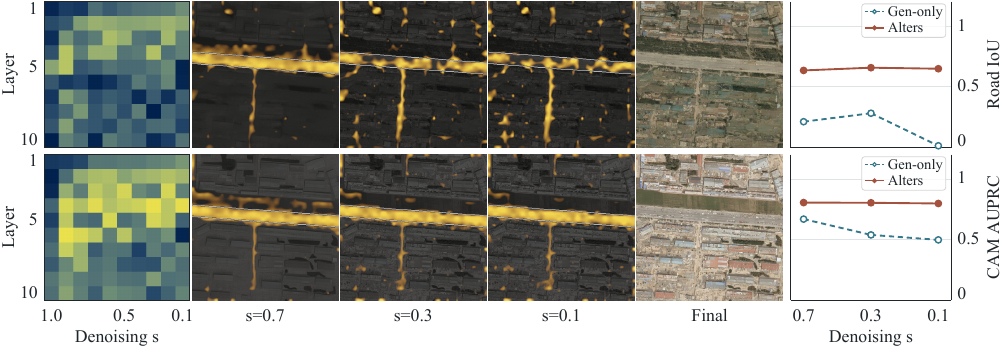}
\caption{Road semantic grounding during LoveDA Urban mask-to-image generation. Rows show Gen-only (top), Alters (bottom). CAMs: pixel-percentile ranks (top 20\%); white contours: ground-truth roads. AUPRC: precision--recall area. Denoising: $s=1$ (noise) to $s=0$ (clean).}
\label{fig:semantic-grounding}
\end{figure*}

\paragraph{Task mixture and RTD direction.}
Table~\ref{tab:ema-cycle-ablation} examines whether joint training transfers label semantics to generation. Relative to Gen-only, Joint increases generation mIoU by 11.08 points on LoveDA and 9.84 points on SECOND, while keeping direct-mask performance close to Seg-only. We use Joint as the base configuration for RTD and AC.

Among the three RTD directions, MIM achieves the highest generation mIoU on both datasets and is selected for the final configuration. Relative to Joint, MIM improves generation mIoU on both datasets and also improves $\mathrm{FDr}^{6}$ on SECOND.

This difference is consistent with the one-to-many nature of mask-to-image generation. For a fixed label set and palette, an image has a well-defined semantic mask, whereas a mask can correspond to images with different appearances. The image--mask--image (IMI) cycle reconstructs the original image from a predicted mask, requiring appearance details that the mask does not determine. MIM instead reconstructs the original mask from a generated image, allowing the intermediate image to vary in appearance as long as the specified semantics are preserved.

\begin{figure}[t]
\centering
\includegraphics[width=\columnwidth]{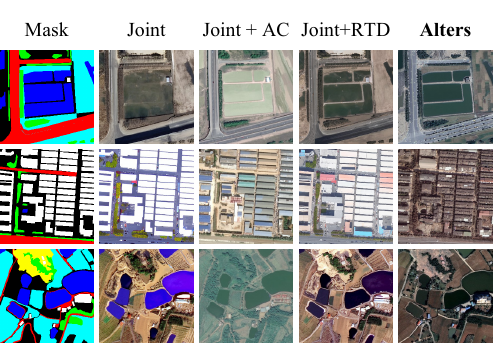}
\setlength{\abovecaptionskip}{3pt}
\caption{Qualitative comparison of ablation study results on LoveDA.}
\label{fig:ac-qualitative}
\end{figure}

AC improves Joint's generation mIoU on both datasets and $\mathrm{FDr}^{6}$ on SECOND. Relative to MIM, the Alters variant improves distribution metrics and direct mask prediction on both datasets. It improves generation mIoU on SECOND. Joint and its RTD variant retain mask colors (Figure~\ref{fig:ac-qualitative}).

\paragraph{Benefits of editing pretraining.}
To assess editing pretraining for joint RS generation and dense prediction, we compare SD3-Medium with SD3-UltraEdit~\cite{esser2024sd3,zhao2024ultraedit} and LongCat Dev with LongCat Edit~\cite{meituan2025longcatimage}. We additionally evaluate OmniGen1~\cite{xiao2025omnigen} and our FLUX.2-based model~\cite{blackforestlabs2025flux2} under joint adaptation. Within each pair, the models share the core diffusion architecture and frozen encoders, and undergo 20K joint updates with the same training data and optimization settings (Table~\ref{tab:joint20k-models}). Both editing variants outperform their T2I counterparts on semantic segmentation and change detection, improving LoveDA segmentation mIoU by 6.06 and 12.88 points, respectively. They also improve change generation on SECOND, consistent with the task's formulation as editing a source image to realize specified land-cover changes. Meanwhile, the semantic and structural representations already available in pretrained editors~\cite{wang2026fe2e} also aid adaptation to semantic segmentation and change detection. We therefore initialize Alters from a pretrained image editor. Across all adapted models, our FLUX.2-based model leads the six metrics reported in Table~\ref{tab:joint20k-models}.

\paragraph{Semantic grounding across denoising.}
Following prior diffusion representation analyses~\cite{luo2023diffusionhyperfeatures,kim2025seg4diff}, we probe frozen features across Transformer layers and denoising timesteps with linear classifiers~\cite{alain2017linearprobes} and visualize classifier weight responses~\cite{zhou2016cam}. Figure~\ref{fig:semantic-grounding} shows that Alters makes road semantics decodable earlier and in shallower layers than Gen-only. Its responses align more closely with roads, achieve higher Road IoU and CAM AUPRC, and remain stable through late denoising. Together with the task mixture ablation, this indicates that dense prediction supervision strengthens spatial semantics in the generation pathway.

\section{Conclusion}
We presented Alters, a shared editor unifying RS generation and dense prediction through image--mask translation. UniGen supports joint single- and bi-temporal training with semantic reconstruction and anti-copy constraints. In paired comparisons, adapted editors outperform their text-to-image counterparts on dense prediction. Dense prediction supervision also improves generation semantics. Alters is competitive across four tasks. Future work will improve category and directional change recognition while balancing semantic consistency and visual quality.

\end{bibunit}

\clearpage
\appendix
\setcounter{section}{0}
\setcounter{table}{0}
\setcounter{figure}{0}
\setcounter{equation}{0}
\renewcommand{\thesection}{S\arabic{section}}
\renewcommand{\theHsection}{S\arabic{section}}
\renewcommand{\thetable}{S\arabic{table}}
\renewcommand{\theHtable}{S\arabic{table}}
\renewcommand{\thefigure}{S\arabic{figure}}
\renewcommand{\theHfigure}{S\arabic{figure}}
\renewcommand{\theequation}{S\arabic{equation}}
\renewcommand{\theHequation}{S\arabic{equation}}

\begin{bibunit}
\makeappendixtitle
\raggedbottom
\setlength{\textfloatsep}{10pt plus 2pt minus 2pt}
\setlength{\dbltextfloatsep}{10pt plus 2pt minus 2pt}
\setlength{\intextsep}{6pt plus 2pt minus 2pt}
\setlength{\floatsep}{8pt plus 2pt minus 2pt}

\section{Experimental datasets}
\label{sec:supp-datasets}

\subsection{UniGen training corpus}

UniGen draws on 19 public RS sources with land cover, object, binary change, or semantic change annotations. After harmonization, 821,775 metadata entries yield 1,834,395 task instances: 655,120 for image generation, 720,487 for semantic segmentation, 224,012 for change generation, and 234,776 for change detection. These instances reference 754,052 unique images and 952,418 unique masks and cover 74 single-temporal foreground classes and 33 directional change classes. Table~\ref{tab:supp-unigen-sources} reports the contribution of each source.

\begin{table*}[t]
\caption{Task composition of the 19 sources used for UniGen.}
\label{tab:supp-unigen-sources}
\centering
\footnotesize
\begin{tabular}{@{}lcccccc@{}}
\toprule
Source package & \shortstack{Image\\generation} & \shortstack{Semantic\\segmentation} & \shortstack{Change\\generation} & \shortstack{Change\\detection} & Total & \shortstack{Original\\supervision} \\
\midrule
FUSU~\cite{yuan2024fusu} & 125,504 & 125,504 & 125,504 & 125,504 & 502,016 & Semantic change \\
Globe230K~\cite{shi2023globe230k} & 232,819 & 232,819 & 0 & 0 & 465,638 & Land cover \\
WHU-Mix~\cite{luo2023diverse} & 52,129 & 52,129 & 0 & 0 & 104,258 & Buildings \\
RISBench~\cite{dong2024cross} & 0 & 49,367 & 0 & 0 & 49,367 & Referring targets \\
Airbus Ship~\cite{airbus2018ship} & 42,556 & 42,556 & 0 & 0 & 85,112 & Ships \\
S2Looking~\cite{shen2021s2looking} & 0 & 0 & 80,000 & 40,000 & 120,000 & Binary change \\
Hi-UCD~\cite{tian2022large} & 76,800 & 76,800 & 0 & 38,400 & 192,000 & Semantic change \\
DeepGlobe Road~\cite{demir2018deepglobe} & 24,904 & 24,904 & 0 & 0 & 49,808 & Roads \\
FarmSeg-VL~\cite{tao2025large} & 20,333 & 20,333 & 0 & 0 & 40,666 & Farmland \\
HRMS-SCD~\cite{guo2025hrmsscd} & 38,080 & 38,080 & 0 & 19,040 & 95,200 & Semantic change \\
PV-DatasetNinja~\cite{jiang2021multi} & 12,929 & 12,929 & 0 & 0 & 25,858 & Photovoltaics \\
Satellite Imagery DN~\cite{alchimowicz2022semanticsegmentation} & 11,607 & 11,607 & 0 & 0 & 23,214 & Binary semantics \\
FOTBCD-Instances~\cite{moubane2026fotbcd} & 0 & 16,000 & 16,000 & 8,000 & 40,000 & Binary change \\
LSRV~\cite{lu2021gamsnet} & 5,093 & 5,093 & 0 & 0 & 10,186 & Roads \\
PV Multi-Resolution~\cite{jiang2021multi} & 3,716 & 3,716 & 0 & 0 & 7,432 & Photovoltaics \\
EarthMiss~\cite{zhou2026remote} & 3,355 & 3,355 & 0 & 0 & 6,710 & Land cover \\
OpenEarthMap~\cite{xia2023openearthmap} & 2,687 & 2,687 & 0 & 0 & 5,374 & Land cover \\
CNAM-CD(V1)~\cite{zhou2023signet} & 0 & 0 & 2,508 & 2,508 & 5,016 & Semantic change \\
OpenWUSU512~\cite{shi2023multi} & 2,608 & 2,608 & 0 & 1,324 & 6,540 & Semantic change \\
\midrule
\textbf{Total} & \textbf{655,120} & \textbf{720,487} & \textbf{224,012} & \textbf{234,776} & \textbf{1,834,395} & \\
\bottomrule
\end{tabular}

\end{table*}

\subsection{Comparison protocols}

The semantic segmentation experiments evaluate transfer across datasets with the class names and label definitions prescribed by each benchmark. Table~\ref{tab:supp-evaluation-datasets} summarizes the evaluation splits, sample counts, and target label sets.

\begin{table*}[t]
\caption{Evaluation datasets and splits.}
\label{tab:supp-evaluation-datasets}
\centering
\footnotesize
\begin{tabular}{@{}lllrc@{}}
\toprule
Dataset & Tasks & Split & Samples & Evaluated classes \\
\midrule
LoveDA~\cite{wang2021loveda} & Image generation, semantic segmentation & Val & 1,669 images & 7 \\
FLAIR~\cite{garioud2022flair1} & Semantic segmentation & flair\#1-test & 15,700 images & 12 \\
UAVid~\cite{lyu2020uavid} & Semantic segmentation & Evaluation subset & 270 images & 8 \\
xBD-pre~\cite{gupta2019xbd} & Semantic segmentation & Test, pre-disaster & 933 images & 2 \\
CHN6-CUG~\cite{zhu2021chn6} & Semantic segmentation & Val & 903 images & 2 \\
LEVIR-CD~\cite{chen2020levircd} & Change detection & Test & 128 pairs & 2 \\
SECOND~\cite{yang2020second,li2026dynamicearth} & Change detection & Val & 593 pairs & 7 \\
 & Change generation & Test & 1,694 pairs & 7 \\
\bottomrule
\end{tabular}

\end{table*}

\paragraph{Cross-dataset transfer.}
UniGen uses the 19 public sources in Table~\ref{tab:supp-unigen-sources}, excluding all seven evaluation benchmarks in Table~\ref{tab:supp-evaluation-datasets}. We assess cross-dataset transfer under each benchmark's prescribed label set, whose categories may also occur in UniGen. The supervised evaluators and joint-adaptation comparisons use the corresponding benchmark training splits.

\paragraph{Spatial processing.}
All Alters dense prediction evaluations preserve the native image extent and use $512\times512$ tiles without overlap. Predictions are stitched and cropped to the original extent before scoring. Generation uses complete samples without tiling.

\paragraph{LoveDA.}
Because public test masks are unavailable, semantic segmentation uses all 1,669 validation images from the Urban and Rural domains~\cite{wang2021loveda}. The source dataset covers urban and rural imagery from Nanjing, Changzhou, and Wuhan. Its mIoU averages the seven valid semantic classes after excluding no-data pixels. Generation metrics use these 1,669 Val samples (677 Urban and 992 Rural).

\paragraph{FLAIR.}
We evaluate FLAIR on all 15,700 images from the official test split~\cite{garioud2022flair1}. Evaluation retains the first 12 semantic classes and ignores pixels with raw labels 13--19.

\paragraph{UAVid.}
UAVid uses 270 paired images and labels under its eight-class semantic segmentation protocol~\cite{lyu2020uavid}, with mIoU averaged over all classes. Its imagery consists of oblique urban UAV video frames.

\paragraph{xBD-pre.}
xBD-pre evaluates building extraction on the 933 pre-disaster images from the official xBD test split~\cite{gupta2019xbd}. These satellite images cover multiple disaster regions. We report foreground building IoU.

\paragraph{CHN6-CUG.}
CHN6-CUG evaluates road extraction on all 903 images from the validation split~\cite{zhu2021chn6}. The source imagery covers Beijing, Shanghai, Wuhan, Shenzhen, Hong Kong, and Macao. We report foreground road IoU.

\paragraph{LEVIR-CD.}
LEVIR-CD is evaluated on its 128 official test pairs~\cite{chen2020levircd}. The source dataset spans 20 regions in Texas, USA. Alters represents change directionally, predicting a building-change mask for each temporal order, $(I_1,I_2)$ and $(I_2,I_1)$. LEVIR-CD annotations mark building changes regardless of temporal direction. To align these directional outputs with the benchmark annotations, we take the pixel-wise logical OR of the two masks: a pixel is marked as changed if either prediction indicates building change. The resulting binary change map is used to compute changed-class $\mathrm{IoU}_{c}$.

\paragraph{SECOND.}
SECOND uses distinct subsets for change segmentation and generation~\cite{yang2020second}. Its source imagery includes Hangzhou, Chengdu, and Shanghai. Segmentation follows the 593-pair DynamicEarth validation split~\cite{li2026dynamicearth}. $\mathrm{mIoU}_c$ is averaged over the six changed categories. Change generation uses the 1,694 official test pairs. We evaluate both temporal directions: the forward task generates the second image from the first, and the reverse task generates the first image from the second. This yields 3,388 generated images and their corresponding real targets.

\paragraph{Image generation baselines.}
On LoveDA, we compare EarthSynth and SyntheticGen as in-domain baselines, and CRS-Diff, TISynth, Seg2Any, HySCDG, SemanticDraw, MultiDiffusion, and FreestyleNet as out-of-domain baselines. All baselines generate images at $512\times512$.

\paragraph{Change generation baselines.}
On SECOND, we compare RCDGen, ControlNet, DiT-B, and ChangeDiff as in-domain baselines, and AnySD as an out-of-domain baseline. All five baselines generate images at $512\times512$. RCDGen receives the source image and text for one class. ControlNet and AnySD receive the source image, change mask, and text. DiT-B receives the source image and change mask. ChangeDiff independently generates each date from its sparse layout and class-name text.

\paragraph{Semantic segmentation baselines.}
We evaluate VIP, SegEarth-OV, GSNet, and RSKT-Seg with released weights. VIP uses a frozen DINOv3 ViT-L/16 with dino.txt and overlapping sliding-window inference. SegEarth-OV uses CLIP ViT-B/16 with SimFeatUp and residual removal. GSNet uses a checkpoint trained on LandDiscover50K. For building and road extraction, we retain the target category in its multiclass predictions as foreground and treat all other categories as background. RSKT-Seg uses the DLRSD-trained CLIP ViT-L/14@336 checkpoint. We retain each method's spatial preprocessing and restore predictions to the original image extent before computing region and boundary metrics.

\paragraph{Change detection baselines.}
DynamicEarth uses SAM-H, DINOv2-B/14, and SegEarth-OV with SimFeatUp (M-C-I) on both datasets. OpenDPR uses the official support prototypes without training, with joint six-class inference on SECOND. RCDNet uses the released SECOND real-data checkpoint and the building query on LEVIR-CD. All three methods use non-overlapping $512\times512$ tiles for each ordered image pair and stitch predictions back to the original extent before scoring.

\paragraph{RSUniVLM baseline.}
We evaluate the public RSUniVLM checkpoint~\cite{liu2024rsunivlm} on the same seven benchmarks using non-overlapping $512\times512$ tiles. Its training data include LoveDA, UAVid, and source imagery from LEVIR-CD~\cite{liu2024changeagent,liu2022levircc}, so we omit results on these three benchmarks from the main-paper comparison.

\section{Implementation details}
\label{sec:supp-implementation}

\subsection{Model adaptation and optimization}

Alters uses FLUX.2 Klein Base 4B~\cite{blackforestlabs2025flux2} as the pretrained starting point for its shared conditional generator. LoRA adapters~\cite{hu2022lora} are trained in the linear and convolutional layers of the single- and double-stream Transformer blocks. The base Transformer weights, VAE, and Qwen3-4B text encoder~\cite{yang2025qwen3} remain frozen. RTD tracks the trainable parameters with an EMA teacher for the inverse pass. The final model uses MIM for both single- and bi-temporal tasks. Table~\ref{tab:supp-training-config} summarizes the hyperparameters.

\begin{table}[!ht]
\caption{Training and inference configuration.}
\label{tab:supp-training-config}
\centering
\footnotesize
\begin{tabular}{@{}ll@{}}
\toprule
Parameter & Value \\
\midrule
\multicolumn{2}{@{}l}{\textbf{Training}} \\
\midrule
LoRA rank / $\alpha$ & 128 / 128 \\
LoRA dropout & 0 \\
Batch size / precision & 4 / bfloat16 \\
Optimizer & AdamW \\
Learning rate & $5\times10^{-5}$ \\
Warmup & 1K steps, linear \\
Learning-rate schedule & Cosine \\
Task sampling ratio & $3{:}3{:}1{:}1$ \\
Conditioning dropout & 0.10 / 0.05 (image / mask) \\
RTD cycle & MIM \\
RTD / AC weights & $\lambda_{\mathrm{cyc}}=1.0$, $\lambda_{\mathrm{ac}}=0.1$ \\
EMA decay & $\beta=0.99$ \\
\midrule
\multicolumn{2}{@{}l}{\textbf{Inference}} \\
\midrule
Image sampling steps & 50 \\
Mask prediction steps & 1 \\
Generation guidance scale & 2.0 \\
\bottomrule
\end{tabular}
\end{table}

Controlled ablations use $256\times256$ inputs for 300K optimizer steps. The final model is initialized from the 256-resolution checkpoint and trained for another 300K steps at $512\times512$. AdamW uses $\beta_1=0.9$, $\beta_2=0.999$, $\epsilon=10^{-8}$, zero weight decay, and gradient clipping at 1.0. The linear warmup starts from $10^{-8}$. Homogeneous batches follow the task order image generation, change generation, semantic segmentation, and change detection for the ratio in Table~\ref{tab:supp-training-config}.

The EMA teacher is updated after every optimizer step, and the paired inverse pass is evaluated every two optimizer steps. Image inference uses flow sampling. Mask inference starts from pure noise and applies nearest-color projection onto the instance palette after one prediction.

Training uses one NVIDIA RTX PRO 6000 GPU with 96 GB memory, 22 Intel Xeon Platinum 8470Q vCPUs, and 110 GB host memory. The software environment is Ubuntu 22.04, Python 3.12, PyTorch 2.8.0, and CUDA 12.8.

\subsection{Timestep sampling}

We use $s=0$ for clean data and $s=1$ for pure noise. Image targets follow a logit-normal distribution,
\begin{equation}
s_{\mathrm{img}}=\left(1+\exp(-u)\right)^{-1},
\qquad u\sim\mathcal{N}(0,1).
\end{equation}
Mask targets follow the long-tailed GenMask schedule~\cite{yang2026genmask}, converted to this convention:
\begin{equation}
\begin{array}{l}
\displaystyle s_{\mathrm{mask}}
=1-\mathrm{clip}\!\left(
0.05\sqrt{\frac{v}{1-v}}, 0.001, 0.999
\right), \\
v\sim\mathcal{U}(0,1).
\end{array}
\end{equation}
The main paper denotes these distributions by $q_{\mathrm{img}}$ and $q_{\mathrm{mask}}$. The teacher pass samples a new timestep and Gaussian noise independently of the student pass. It uses the image schedule for image reconstruction and the mask schedule for mask reconstruction.

\section{Evaluation metrics and frozen evaluators}
\label{sec:supp-metrics}

\subsection{Image generation metrics}

We adapt the representation-normalized evaluation of FD-loss~\cite{yang2026fdloss} to each benchmark. Let $\mathcal{T}$ denote real training targets, $\mathcal{V}$ real held-out targets, and $\mathcal{G}$ the saved outputs for exactly the same held-out sample IDs. For each frozen feature extractor $\phi_k$, we normalize the generated-to-reference Fr\'echet distance by the real-held-out-to-reference distance:
\begin{equation}
\mathrm{FDr}^{6}
=\frac{1}{6}\sum_{k=1}^{6}
\frac{\mathrm{FD}\!\left(\phi_k(\mathcal{G}),\phi_k(\mathcal{T})\right)}
{\mathrm{FD}\!\left(\phi_k(\mathcal{V}),\phi_k(\mathcal{T})\right)}.
\end{equation}
Here, $\mathcal{T}$ is the real reference pool, $\mathcal{V}$ the real calibration pool, and $\mathcal{G}$ the generated query pool.

Each denominator is computed from the benchmark's own real images and shared across methods at the same output resolution.

For LoveDA, $\mathcal{T}$ contains the 2,522 real training images, while $\mathcal{V}$ contains the 1,669 real validation images and $\mathcal{G}$ their corresponding generated outputs.

For SECOND, $\mathcal{T}$ contains both images from each of the 2,968 training pairs, totaling 5,936 images. If this partition is stored separately as 2,375 training and 593 validation pairs, the two subsets are combined only to construct $\mathcal{T}$. The real calibration pool $\mathcal{V}$ and generated query pool $\mathcal{G}$ each contain 3,388 targets from the two directions of the 1,694 test pairs. Within each pool, features from both temporal directions are pooled before computing FD.

We use Inception at $299\times299$. ImageNet-22K ConvNeXt-V2 Base~\cite{woo2023convnextv2}, MAE ViT-L/16~\cite{he2022masked}, and SigLIP2 So400m/16~\cite{tschannen2025siglip2} are evaluated at $224\times224$. DINOv2 ViT-L/14~\cite{oquab2023dinov2} and OpenAI CLIP ViT-L/14~\cite{radford2021learning} are evaluated at $256\times256$.

$\mathrm{FD}_{\mathrm{Sat}}$ uses a DINOv3 ViT-L/16 encoder pretrained on satellite imagery~\cite{simeoni2025dinov3} at $224\times224$. We also report image-space PSNR and SSIM and VGG-based LPIPS. Paired and semantic consistency metrics use the dataset populations described above. LoveDA paired scores use the saved predictions and original Val RGB references at $512\times512$.

\subsection{Frozen evaluator training}

The LoveDA evaluator combines a ConvNeXt-Small DINOv3 backbone pretrained on LVD-1689M with a UPerHead decoder. The decoder fuses all four backbone stages using pyramid pooling at scales $(1,2,3,6)$ and a top-down feature pyramid, then predicts no-data and seven semantic classes from a 256-channel feature map.

The SECOND evaluator uses the same backbone initialization but a separate directional decoder. The shared backbone processes both images and retains a 384-channel feature map at $1/16$ resolution. Two independent branches receive $(F_1,F_2)$ and $(F_2,F_1)$. Each branch applies a $1\times1$ projection, a $3\times3$ refinement block, and a $1\times1$ classifier to predict unchanged and six directional change classes.

Both evaluators are trained for 60K steps with batch size 4, AdamW at $10^{-4}$, a 1K-step warmup followed by cosine decay, weight decay $10^{-4}$, gradient clipping at 1.0, bfloat16 precision, and seed 3407. Both evaluators remain fixed across all methods and are never adapted to generated outputs. Both evaluators are trained exclusively on real data from their respective training splits.

\subsection{Mask and semantic consistency metrics}

For a valid class set $\mathcal{C}$, direct mask prediction uses
\begin{equation}
\mathrm{mIoU}
=\frac{1}{|\mathcal{C}|}
\sum_{c\in\mathcal{C}}
\frac{\mathrm{TP}_c}
{\mathrm{TP}_c+\mathrm{FP}_c+\mathrm{FN}_c}.
\end{equation}

\paragraph{Three-pixel boundary weighted F-measure (WFm).}
Following the public IDGBR protocol~\cite{wang2026idgbr}, we compute WFm from each complete discrete prediction at its native evaluation extent, after stitching tiled outputs when applicable. For a semantic label map $L$, the binary three-pixel boundary operator is
\begin{equation}
B_3(L)=\mathcal{D}_{3\times3}\!\left(
\mathbf{1}\!\left[
\sqrt{\mathcal{S}_x(L)^2+\mathcal{S}_y(L)^2}>0
\right]\right),
\end{equation}
where $\mathcal{S}_x$ and $\mathcal{S}_y$ are $3\times3$ Sobel filters and $\mathcal{D}_{3\times3}$ is one dilation with a $3\times3$ all-ones kernel. Every transition between retained semantic class IDs is treated as an edge, and its complement as non-edge. Ground-truth ignore pixels and their two-pixel Sobel/dilation support are excluded.

For image $i$ and binary boundary class $b\in\{0,1\}$, we compute the spatially weighted F-measure $f^w_{i,b}$ between the corresponding predicted and ground-truth indicators using $\beta=1$ and Gaussian scale $\sigma=5$. Let $\mathcal{I}_b$ contain the images in which class $b$ is present in the ground-truth boundary map. The dataset-level class score and the value reported in the main table are
\begin{equation}
\begin{array}{l}
\displaystyle\bar f^w_b=\frac{1}{|\mathcal{I}_b|}
\sum_{i\in\mathcal{I}_b} f^w_{i,b},\\
\displaystyle\mathrm{WFm}_{3\mathrm{px}}
=100\min_{b:\bar f^w_b>0}\bar f^w_b.
\end{array}
\end{equation}
For each boundary class, we average $f^w$ over images in which it is present and report the smaller positive mean.

$\mathrm{mIoU}_{\mathrm{Gen}}$ measures whether each generated image realizes its conditioning mask. On LoveDA, a frozen segmenter predicts seven semantic classes from the generated image, and the prediction is compared with the conditioning mask. On SECOND, a frozen directional detector predicts changes from the real source image and generated target image. The prediction is compared with the corresponding directional mask. The score averages IoU over the six changed categories. The unchanged class is excluded from the average but remains a negative class.

As a real-image reference, the frozen LoveDA evaluator achieves $52.77\%$ mIoU on the 1,669 real validation images at $512\times512$. The frozen SECOND evaluator achieves $38.56\%$ changed-class mIoU on the 1,694 real test pairs evaluated in both directions (3,388 directional targets), also at $512\times512$. These scores characterize evaluator accuracy on real targets and serve as reference values.

\section{Additional results}
\label{sec:supp-additional-results}

\subsection{Mask inference steps}

We vary the number of denoising steps on a fixed LoveDA validation subset of 100 images, equally divided between Urban and Rural.

\begin{table}[ht]
\caption{Ablation of mask inference steps on the fixed 100-image LoveDA validation subset.}
\label{tab:supp-mask-steps}
\centering
\footnotesize
\begin{tabular}{@{}lcccc@{}}
\toprule
Steps & 1 & 10 & 25 & 50 \\
\midrule
mIoU $\uparrow$ & 38.60 & \textbf{38.82} & 38.58 & 38.48 \\
\bottomrule
\end{tabular}

\end{table}

\begin{table}[!ht]
\caption{EMA decay ablation on LoveDA. All variants are evaluated at $256\times256$.}
\label{tab:ema-decay-ablation}
\centering
\footnotesize
\begin{tabular}{@{}ccccc@{}}
\toprule
$\beta$ & $\mathrm{FDr}^{6}\downarrow$ & $\mathrm{FD}_{\mathrm{Sat}}\downarrow$ & $\mathrm{mIoU}_{\mathrm{Gen}}\uparrow$ & mIoU$\uparrow$ \\
\midrule
$0$ & 2.51 & 4.52 & 16.11 & 29.74 \\
0.99  & \textbf{1.72} & \textbf{2.99} & 33.51 & \textbf{36.44} \\
0.999 & 2.24 & 4.35 & \textbf{33.68} & 33.68 \\
\bottomrule
\end{tabular}

\end{table}

\begin{table*}[t]
\caption{CFG sensitivity at $256\times256$, 50 sampling steps, seed 0. $\mathrm{mIoU}_{\mathrm{Gen}}$ is a percentage. Bold indicates the best result for each dataset and metric.}
\label{tab:supp-cfg-sensitivity}
\centering
\footnotesize
\setlength{\tabcolsep}{3pt}
\begin{tabular*}{\textwidth}{@{\extracolsep{\fill}}r*{12}{c}@{}}
\toprule
 & \multicolumn{6}{c}{\textbf{LoveDA Val}} & \multicolumn{6}{c}{\textbf{SECOND Test}} \\
\cmidrule(lr){2-7}\cmidrule(lr){8-13}
$g$ & $\mathrm{FDr}^{6}\downarrow$ & $\mathrm{FD}_{\mathrm{Sat}}\downarrow$ & PSNR$\uparrow$ & SSIM$\uparrow$ & LPIPS$\downarrow$ & $\mathrm{mIoU}_{\mathrm{Gen}}\uparrow$ & $\mathrm{FDr}^{6}\downarrow$ & $\mathrm{FD}_{\mathrm{Sat}}\downarrow$ & PSNR$\uparrow$ & SSIM$\uparrow$ & LPIPS$\downarrow$ & $\mathrm{mIoU}_{\mathrm{Gen}}\uparrow$ \\
\midrule
1.0 & \textbf{1.70} & \textbf{3.68} & \textbf{12.06} & 0.224 & 0.626 & 30.46 & \textbf{4.75} & \textbf{1.18} & \textbf{12.57} & \textbf{0.214} & 0.564 & 20.41 \\
1.5 & 1.89 & 3.78 & 11.82 & \textbf{0.228} & \textbf{0.625} & 33.60 & 5.64 & 1.30 & 12.43 & 0.212 & \textbf{0.563} & 24.16 \\
2.0 & 2.09 & 4.00 & 11.49 & 0.228 & 0.627 & \textbf{34.43} & 6.84 & 1.48 & 12.12 & 0.211 & 0.564 & 26.22 \\
3.0 & 2.44 & 4.48 & 10.85 & 0.222 & 0.634 & 33.99 & 9.49 & 1.93 & 11.40 & 0.205 & 0.572 & 28.03 \\
4.0 & 2.75 & 4.97 & 10.32 & 0.216 & 0.642 & 32.41 & 12.05 & 2.44 & 10.81 & 0.198 & 0.582 & \textbf{28.59} \\
6.0 & 3.21 & 5.71 & 9.61 & 0.205 & 0.659 & 29.27 & 16.15 & 3.28 & 10.13 & 0.187 & 0.600 & 27.51 \\
\bottomrule
\end{tabular*}
\end{table*}

Table~\ref{tab:supp-mask-steps} shows little variation in mIoU: ten steps improve on one step by only 0.22 points, with no further gain from additional steps. We therefore use one-step mask inference.

\subsection{EMA teacher}
\label{sec:supp-ema-decay}

At $\beta=0$, the inverse-task branch retains the student parameters without temporal averaging. The $\beta=0.99$ checkpoint uses $\lambda_{\mathrm{cyc}}=\lambda_{\mathrm{ac}}=0.1$ at $256\times256$, while the other rows retain historical configurations. Table~\ref{tab:ema-decay-ablation} therefore does not isolate decay alone. We use $\beta=0.99$ for its lowest distribution distances and highest segmentation mIoU.

\subsection{CFG sensitivity}
\label{sec:supp-cfg-sensitivity}

We vary classifier-free guidance (CFG) from $g=1$ to 6 for a fixed $256\times256$ checkpoint, with the sampling settings in Table~\ref{tab:supp-cfg-sensitivity}. Each sample retains the same initial noise across scales. Metrics use the saved RGB outputs.

Moderate guidance improves mask agreement, with the highest $\mathrm{mIoU}_{\mathrm{Gen}}$ at $g=2$ on LoveDA and $g=4$ on SECOND. Both distribution distances increase with guidance strength. We use $g=2$ on both datasets to balance these objectives.

\subsection{Loss-weight sensitivity}
\label{sec:supp-loss-weight-sensitivity}

We compare RTD and anti-copy weights in Table~\ref{tab:supp-loss-weight-sensitivity}.

\begin{table}[!htbp]
\caption{RTD and AC weights at $256\times256$, 300K updates. Bold marks the best values.}
\label{tab:supp-loss-weight-sensitivity}
\centering
\footnotesize
\setlength{\tabcolsep}{3pt}
\begin{tabular}{@{}cc*{4}{c}@{}}
\toprule
\multicolumn{6}{c}{\textbf{LoveDA}} \\
\midrule
$\lambda_{\mathrm{cyc}}$ & $\lambda_{\mathrm{ac}}$ & $\mathrm{FDr}^{6}\downarrow$ & $\mathrm{FD}_{\mathrm{Sat}}\downarrow$ & $\mathrm{mIoU}_{\mathrm{Gen}}\uparrow$ & $\mathrm{mIoU}\uparrow$ \\
\midrule
0 & 0.1 & 2.22 & 3.45 & 30.54 & 33.45 \\
0.01 & 0.1 & 2.29 & 3.61 & 31.42 & 32.17 \\
0.1 & 0.01 & 1.84 & 3.72 & 30.62 & 35.57 \\
0.1 & 0.1 & 1.75 & \textbf{2.81} & 33.51 & 34.68 \\
0.1 & 1.0 & 1.99 & 4.37 & 25.06 & 35.08 \\
1.0 & 0 & 2.23 & 3.35 & \textbf{36.65} & 33.88 \\
1.0 & 0.1 & \textbf{1.72} & 2.99 & 34.63 & \textbf{36.44} \\
1.0 & 1.0 & 2.32 & 4.40 & 27.35 & 34.37 \\
\midrule
\multicolumn{6}{c}{\textbf{SECOND}} \\
\midrule
$\lambda_{\mathrm{cyc}}$ & $\lambda_{\mathrm{ac}}$ & $\mathrm{FDr}^{6}\downarrow$ & $\mathrm{FD}_{\mathrm{Sat}}\downarrow$ & $\mathrm{mIoU}_{\mathrm{Gen}}\uparrow$ & $\mathrm{mIoU}_{c}\uparrow$ \\
\midrule
0 & 0.1 & 6.19 & 1.51 & 18.25 & 11.66 \\
0.01 & 0.1 & 6.02 & 1.42 & 18.32 & 12.17 \\
0.1 & 0.01 & 5.67 & 1.28 & 19.11 & 18.54 \\
0.1 & 0.1 & \textbf{5.62} & \textbf{1.00} & 18.48 & 17.71 \\
0.1 & 1.0 & 5.86 & 1.31 & 19.14 & 18.85 \\
1.0 & 0 & 5.94 & 1.64 & 18.04 & 17.83 \\
1.0 & 0.1 & 5.71 & 1.09 & \textbf{19.48} & \textbf{20.96} \\
1.0 & 1.0 & 5.88 & 1.13 & 17.52 & 15.79 \\
\bottomrule
\end{tabular}
\end{table}

At $\lambda_{\mathrm{ac}}=0.1$, stronger RTD improves both generation mIoUs and SECOND detection. At $\lambda_{\mathrm{cyc}}=1$, setting $\lambda_{\mathrm{ac}}=0.1$ improves seven metrics over $\lambda_{\mathrm{ac}}=0$, with lower LoveDA generation mIoU. Increasing $\lambda_{\mathrm{ac}}$ to 1 then worsens all eight metrics.

\subsection{Mask-color residuals}
\label{sec:supp-hue-residual}

We quantify mask-color residuals on $N=1{,}669$ LoveDA validation images at $256\times256$. Let $I_i$ denote a generated or real image, $C_i$ its conditioning mask, and $\Omega_i$ its valid-pixel set. The per-image match rate $r_i$ and dataset residual rate $R_{\mathrm{color}}$ (\%) are
\begin{equation}
\begin{array}{l}
\displaystyle r_i = \frac{\sum_{p\in\Omega_i}\mathbf{1}\!\left[\Delta E_{00}(I_i(p),C_i(p))\leq10\right]}{|\Omega_i|},\\
\displaystyle R_{\mathrm{color}} = \frac{100}{N}\sum_{i=1}^{N}r_i.
\end{array}
\label{eq:supp-color-residual}
\end{equation}
Here $\mathbf{1}[\cdot]$ is the indicator function and $\Delta E_{00}$ is the CIEDE2000 color difference in CIELAB (D65). All seven mask colors, including black and white, are included.

\begin{table}[!ht]
\caption{Mask-color residuals at $\Delta E_{00}\leq10$ on LoveDA.}
\label{tab:supp-hue-residual}
\centering
\footnotesize
\begin{tabular}{@{}lc@{}}
\toprule
Model & Color residual (\%) \\
\midrule
Joint & 7.48 \\
Joint + AC & 2.64 \\
Joint + RTD & 2.58 \\
Alters & 2.08 \\
Real-image reference & 1.40 \\
\bottomrule
\end{tabular}
\end{table}

The residual rate decreases by 4.84 percentage points from Joint to Joint + AC, and by 0.50 points from Joint + RTD to Alters (Table~\ref{tab:supp-hue-residual}). This diagnostic measures color similarity and does not directly identify copying events.

\subsection{Qualitative results}
\label{sec:supp-qualitative}

\begin{figure*}[p]
\centering
\includegraphics[width=\textwidth]{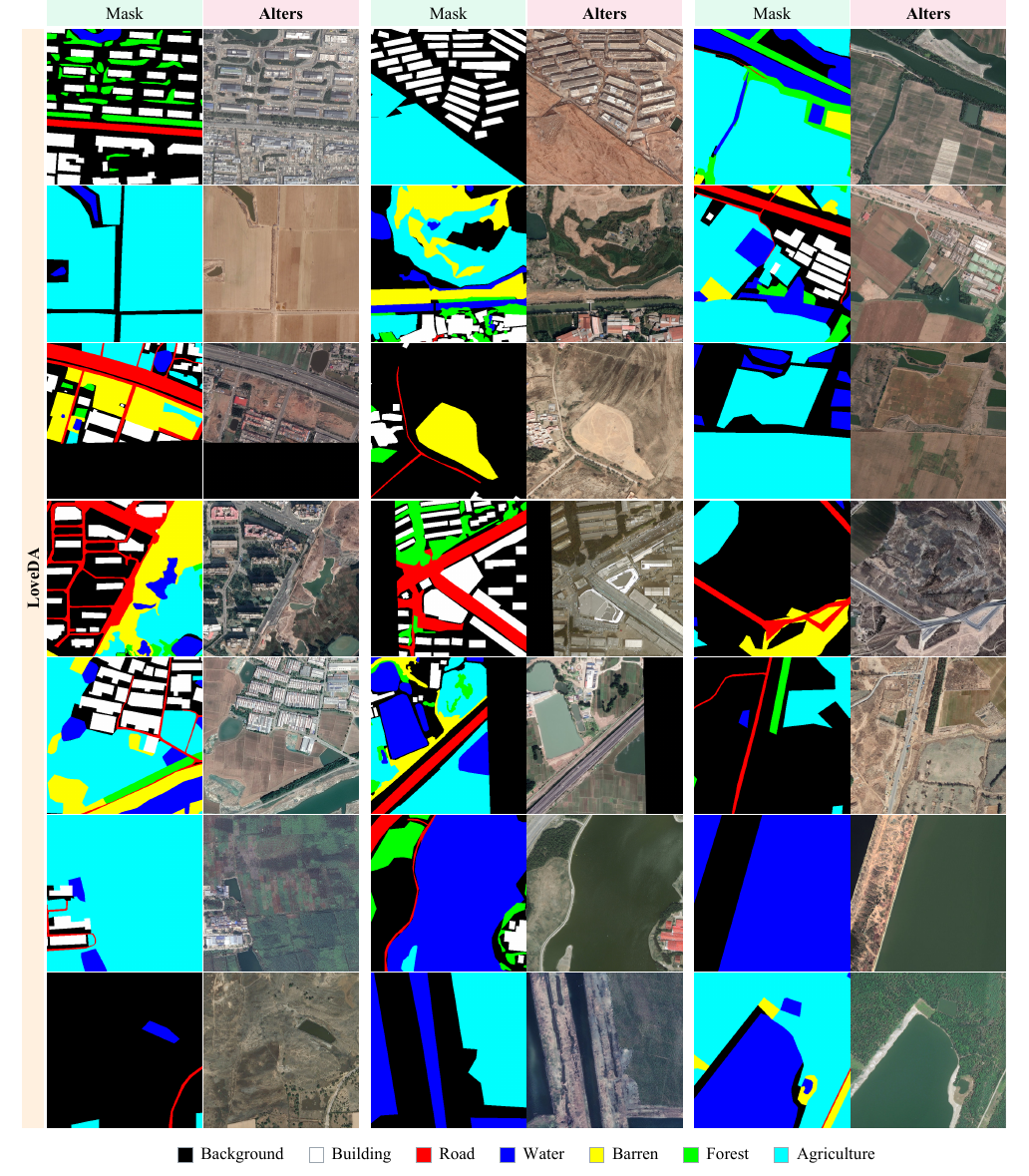}
\caption{LoveDA mask-to-image generation at $512\times512$. Each pair shows the conditioning semantic mask and the corresponding Alters output.}
\label{fig:supp-loveda-random-generation}
\end{figure*}

\begin{figure*}[p]
\centering
\includegraphics[width=\textwidth]{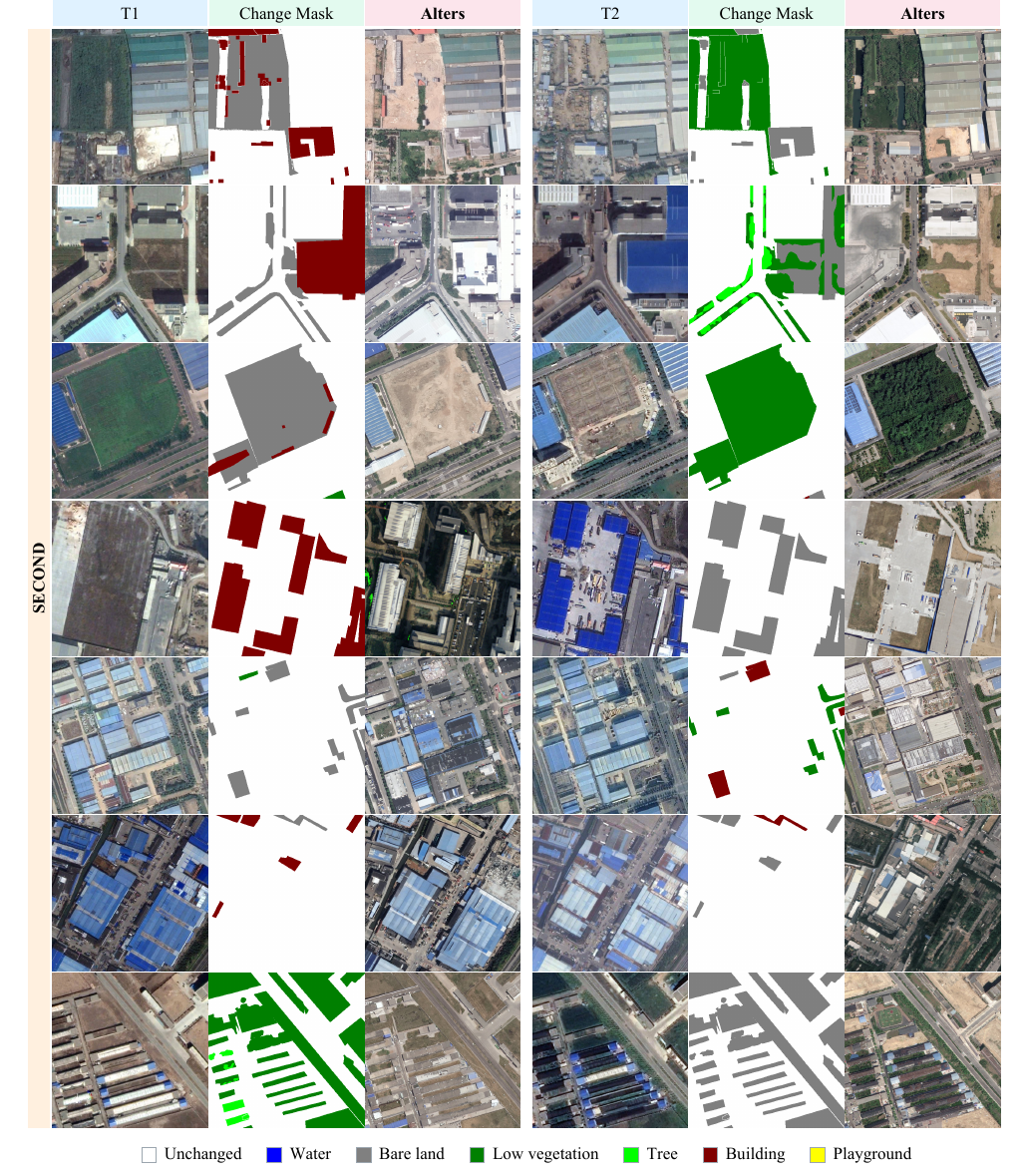}
\caption{Bidirectional SECOND change generation at $512\times512$. Each triplet shows T1 or T2, the change mask, and Alters output. The two input images are each other's real targets.}
\label{fig:supp-second-random-generation}
\end{figure*}

\begin{figure*}[p]
\centering
\includegraphics[width=\textwidth]{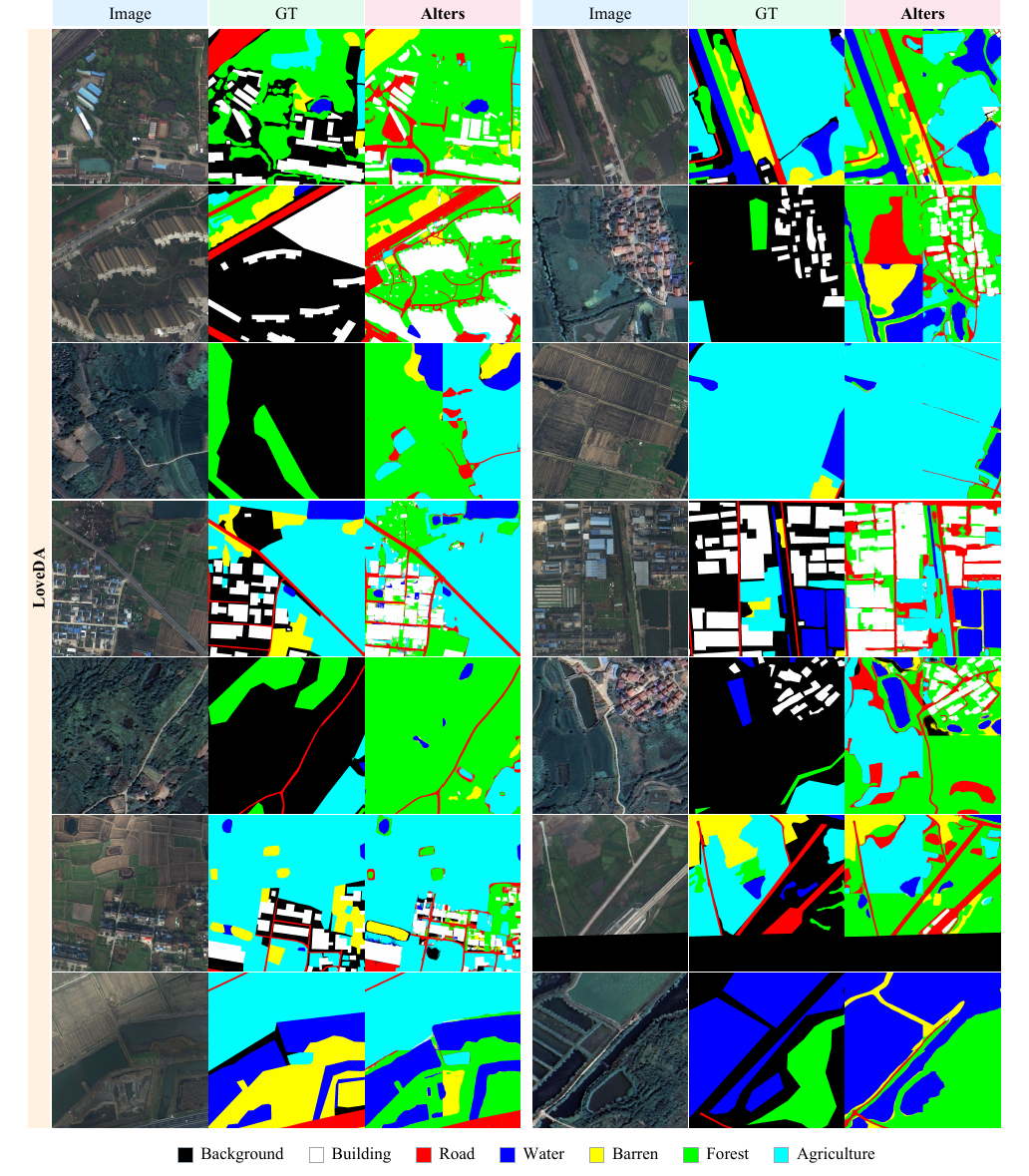}
\caption{Alters semantic segmentation on LoveDA. Each triplet shows the input image, ground-truth mask, and predicted mask.}
\label{fig:supp-loveda-seg}
\end{figure*}

\begin{figure*}[p]
\centering
\includegraphics[width=\textwidth]{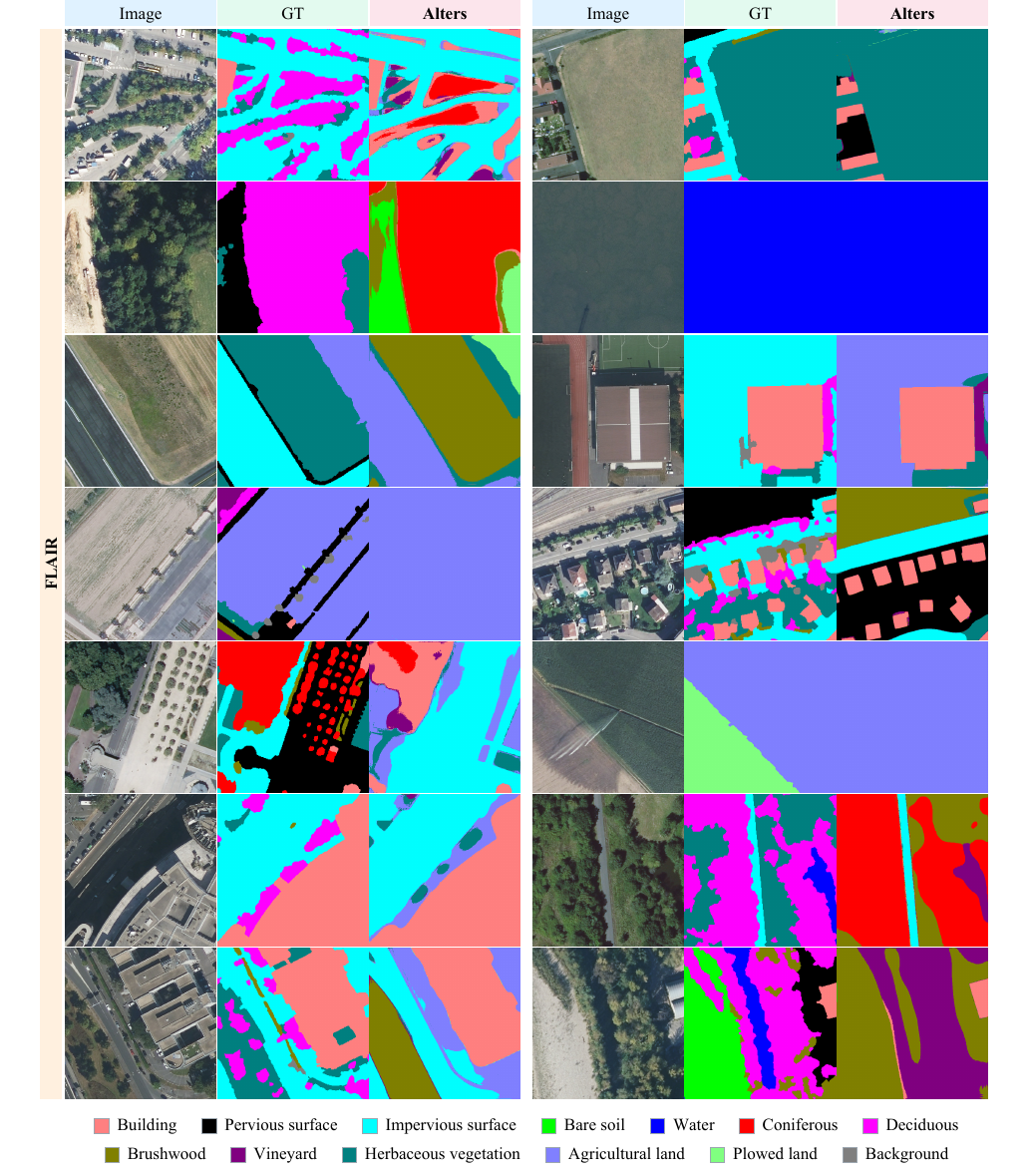}
\caption{Alters semantic segmentation on FLAIR. Each triplet shows the input image, ground-truth mask, and predicted mask.}
\label{fig:supp-flair-seg}
\end{figure*}

\begin{figure*}[p]
\centering
\includegraphics[width=\textwidth]{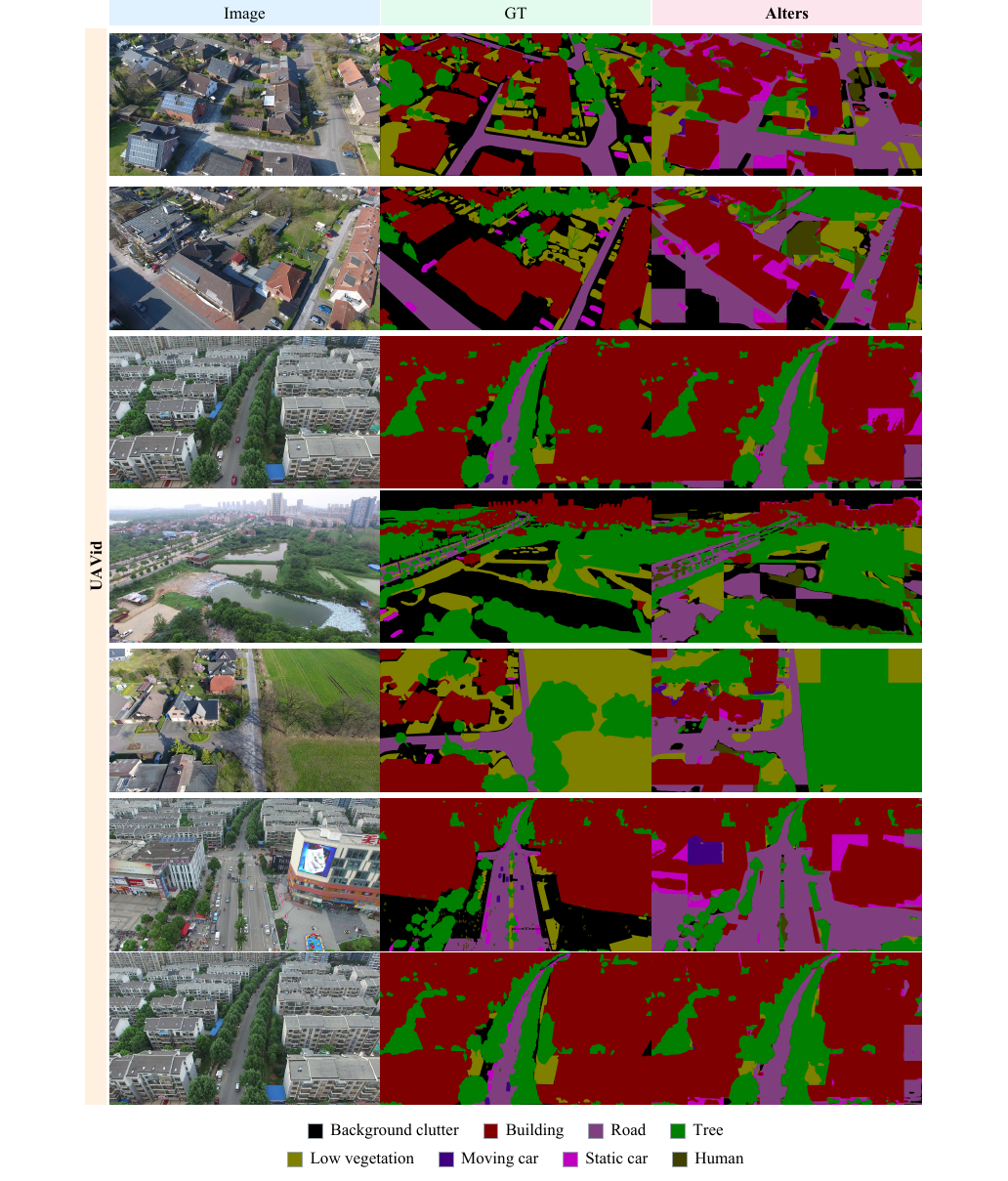}
\caption{Alters semantic segmentation on UAVid. Each triplet shows the input image, ground-truth mask, and predicted mask.}
\label{fig:supp-uavid-seg}
\end{figure*}

\begin{figure*}[p]
\centering
\includegraphics[width=\textwidth]{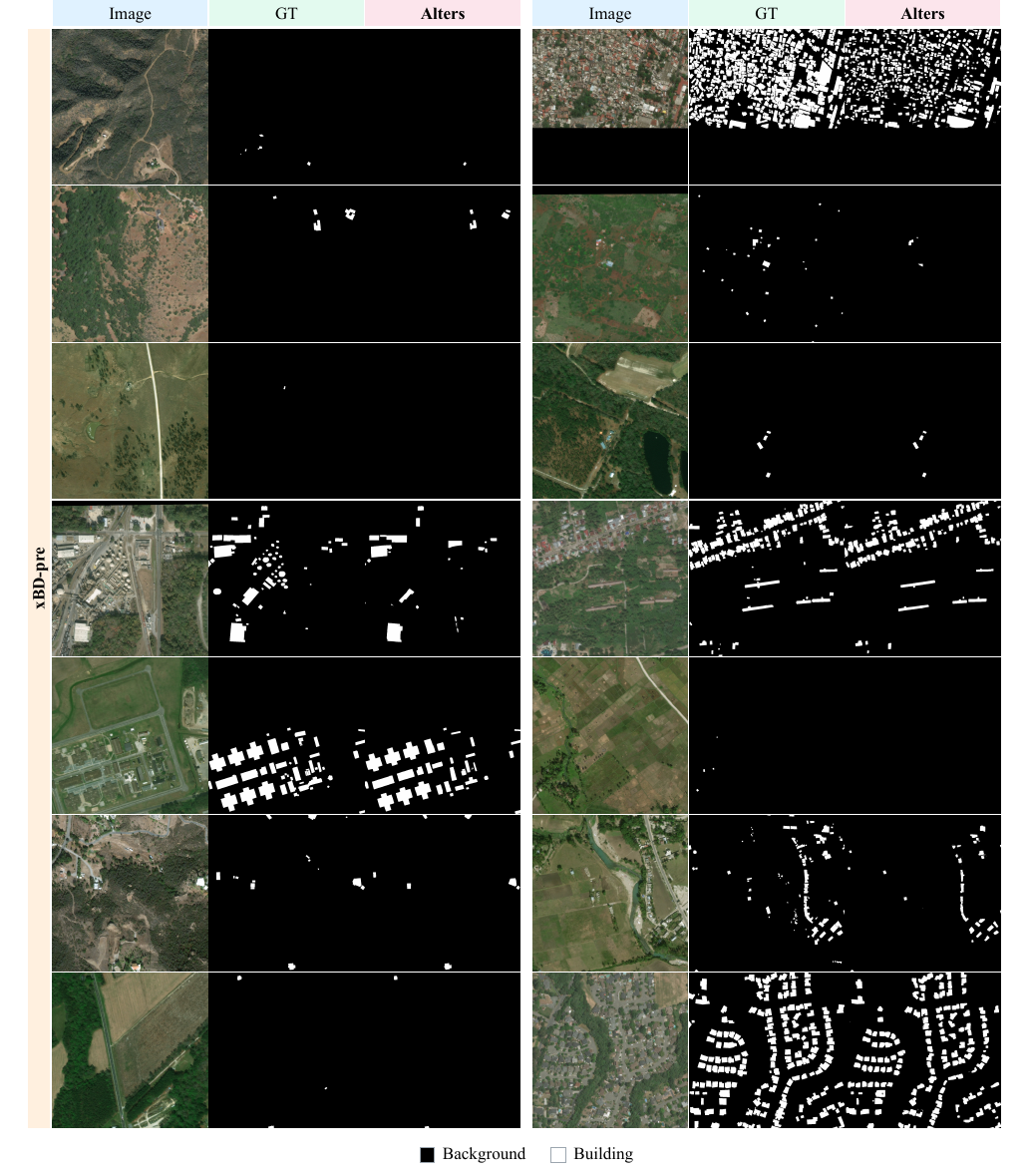}
\caption{Alters building extraction on xBD-pre. Each triplet shows the input image, ground-truth mask, and predicted mask.}
\label{fig:supp-xbd-seg}
\end{figure*}

\begin{figure*}[p]
\centering
\includegraphics[width=\textwidth]{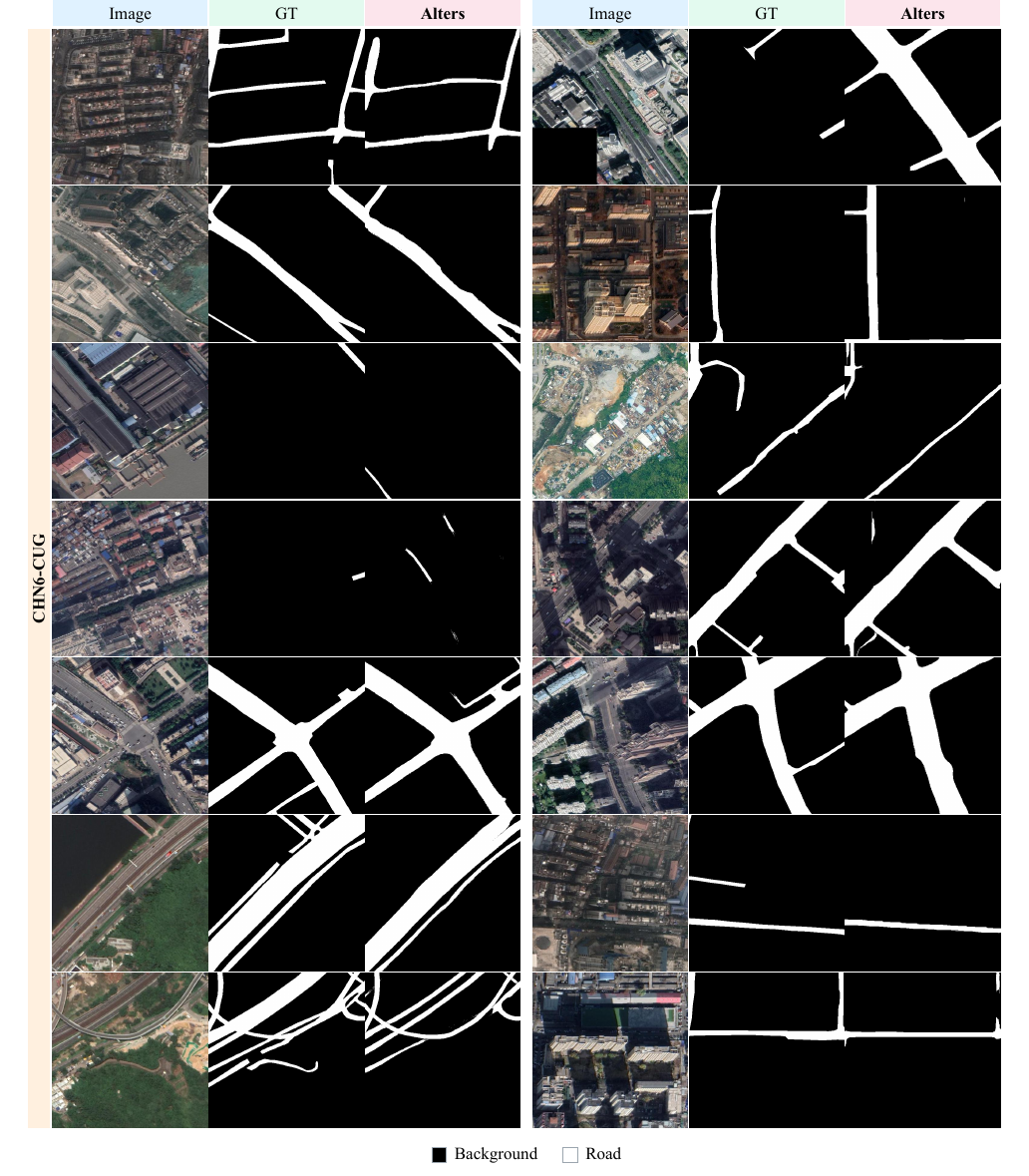}
\caption{Alters road extraction on CHN6-CUG. Each triplet shows the input image, ground-truth mask, and predicted mask.}
\label{fig:supp-chn6-seg}
\end{figure*}

\begin{figure*}[p]
\centering
\includegraphics[width=\textwidth]{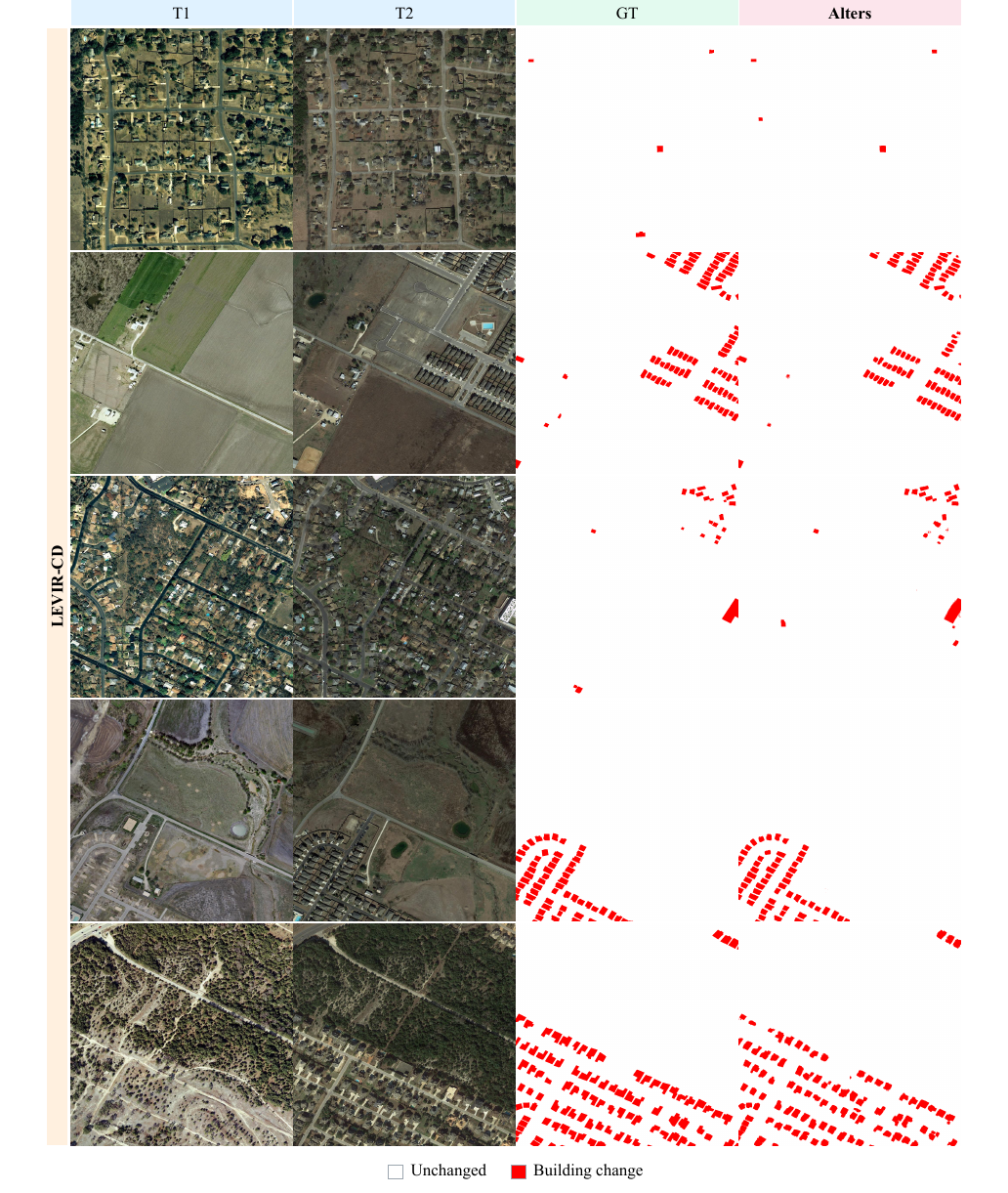}
\caption{Alters change detection on LEVIR-CD. Each row shows the two input images, ground-truth building-change mask, and predicted mask.}
\label{fig:supp-levir-detection}
\end{figure*}

\begin{figure*}[p]
\centering
\includegraphics[width=\textwidth]{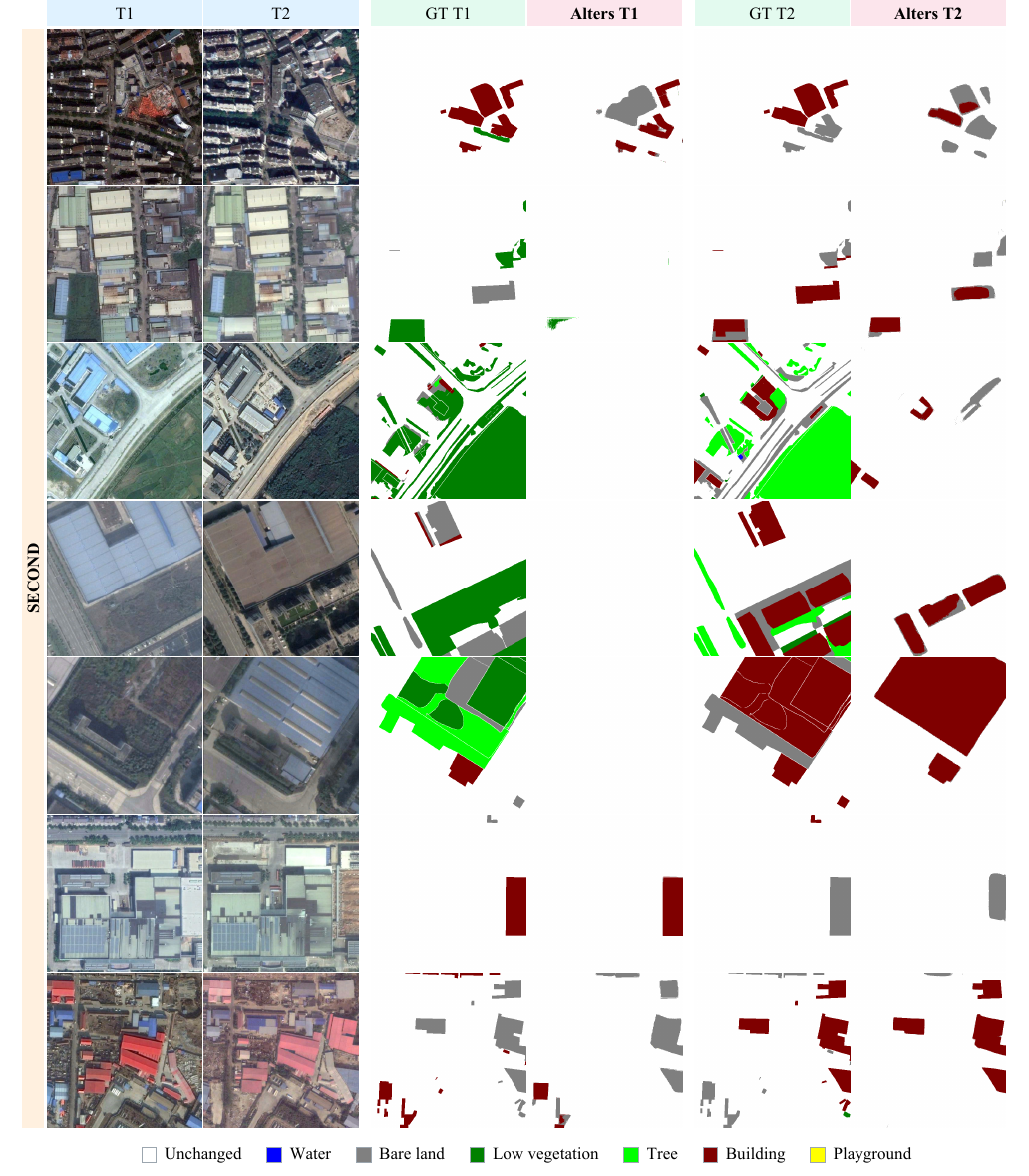}
\caption{Alters semantic change detection on SECOND. Each row shows the two input images and the ground-truth and predicted change categories for each time point.}
\label{fig:supp-second-detection}
\end{figure*}

Figures~\ref{fig:supp-loveda-random-generation} and~\ref{fig:supp-second-random-generation} show $512\times512$ image generation and bidirectional change generation results, respectively. Figures~\ref{fig:supp-loveda-seg}--\ref{fig:supp-second-detection} present qualitative semantic segmentation and change detection results on the seven benchmarks, with examples sampled without considering prediction quality.

\clearpage

\end{bibunit}


{\small
\begin{thebibliography}{59}
\providecommand{\natexlab}[1]{#1}
\providecommand{\url}[1]{\texttt{#1}}
\expandafter\ifx\csname urlstyle\endcsname\relax
  \providecommand{\doi}[1]{doi: #1}\else
  \providecommand{\doi}{doi: \begingroup \urlstyle{rm}\Url}\fi

\bibitem[Alain and Bengio(2017)]{alain2017linearprobes}
Guillaume Alain and Yoshua Bengio.
\newblock Understanding intermediate layers using linear classifier probes.
\newblock In \emph{5th International Conference on Learning Representations,
  Workshop Track Proceedings}, 2017.

\bibitem[Bar-Tal et~al.(2023)Bar-Tal, Yariv, Lipman, and
  Dekel]{bartal2023multidiffusion}
Omer Bar-Tal, Lior Yariv, Yaron Lipman, and Tali Dekel.
\newblock {MultiDiffusion}: Fusing diffusion paths for controlled image
  generation.
\newblock In \emph{Proceedings of the 40th International Conference on Machine
  Learning}, pages 1737--1752. PMLR, 2023.

\bibitem[Benidir et~al.(2025)Benidir, Gonthier, and Mallet]{benidir2025hyscdg}
Yanis Benidir, Nicolas Gonthier, and Clement Mallet.
\newblock The change you want to detect: Semantic change detection in earth
  observation with hybrid data generation.
\newblock In \emph{Proceedings of the IEEE/CVF Conference on Computer Vision
  and Pattern Recognition}, pages 2204--2214, 2025.

\bibitem[{Black Forest Labs}(2025)]{blackforestlabs2025flux2}
{Black Forest Labs}.
\newblock {FLUX.2}: Next generation image generation.
\newblock \url{https://bfl.ai/models/flux-2}, 2025.
\newblock Accessed: 2026-07-10.

\bibitem[{Black Forest Labs} et~al.(2025){Black Forest Labs}, Batifol,
  Blattmann, Boesel, Consul, Diagne, Dockhorn, English, English, Esser,
  et~al.]{labs2025flux}
{Black Forest Labs}, Stephen Batifol, Andreas Blattmann, Frederic Boesel,
  Saksham Consul, Cyril Diagne, Tim Dockhorn, Jack English, Zion English,
  Patrick Esser, et~al.
\newblock {FLUX}.1 {Kontext}: Flow matching for in-context image generation and
  editing in latent space, 2025.

\bibitem[Chen and Shi(2020)]{chen2020levircd}
Hao Chen and Zhenwei Shi.
\newblock A spatial-temporal attention-based method and a new dataset for
  remote sensing image change detection.
\newblock \emph{Remote Sensing}, 12\penalty0 (10):\penalty0 1662, 2020.

\bibitem[Chen et~al.(2026)Chen, Zhang, Wang, Wang, Wang, Huang, Li, Guo, Wang,
  and Du]{chen2026any2any}
Haoyang Chen, Jing Zhang, Di Wang, Hebaixu Wang, Shiqin Wang, Pohsun Huang,
  Jiayuan Li, Haonan Guo, Zheng Wang, and Bo Du.
\newblock {Any2Any}: Unified arbitrary modality translation for remote sensing.
\newblock In \emph{Proceedings of the 43rd International Conference on Machine
  Learning}, 2026.

\bibitem[Dong et~al.(2026)Dong, Yuan, Feng, Zhang, Li, Chen, Luo, Zhang, and
  Fu]{dong2026tisynth}
Runmin Dong, Shuai Yuan, Litong Feng, Jinxiao Zhang, Weijia Li, Mengxuan Chen,
  Bin Luo, Wayne Zhang, and Haohuan Fu.
\newblock Transferable image synthesis for remote sensing semantic segmentation
  via joint reference-semantic fusion.
\newblock \emph{Information Fusion}, 127:\penalty0 103839, 2026.

\bibitem[Esser et~al.(2024)Esser, Kulal, Blattmann, Entezari, M{\"u}ller,
  Saini, Levi, Lorenz, Sauer, Boesel, Podell, Dockhorn, English, Lacey,
  Goodwin, Marek, and Rombach]{esser2024sd3}
Patrick Esser, Sumith Kulal, Andreas Blattmann, Rahim Entezari, Jonas
  M{\"u}ller, Harry Saini, Yam Levi, Dominik Lorenz, Axel Sauer, Frederic
  Boesel, Dustin Podell, Tim Dockhorn, Zion English, Kyle Lacey, Alex Goodwin,
  Yannik Marek, and Robin Rombach.
\newblock Scaling rectified flow transformers for high-resolution image
  synthesis, 2024.

\bibitem[Garioud et~al.(2022)Garioud, Peillet, Bookjans, Giordano, and
  Wattrelos]{garioud2022flair1}
Anatol Garioud, St{\'e}phane Peillet, Eva Bookjans, S{\'e}bastien Giordano, and
  Boris Wattrelos.
\newblock {FLAIR} \#1: Semantic segmentation and domain adaptation dataset,
  2022.

\bibitem[Geng et~al.(2024)Geng, Yang, Hang, Li, Gu, Zhang, Bao, Zhang, Li, Hu,
  Chen, and Guo]{geng2024instructdiffusion}
Zigang Geng, Binxin Yang, Tiankai Hang, Chen Li, Shuyang Gu, Ting Zhang,
  Jianmin Bao, Zheng Zhang, Houqiang Li, Han Hu, Dong Chen, and Baining Guo.
\newblock {InstructDiffusion}: A generalist modeling interface for vision
  tasks.
\newblock In \emph{Proceedings of the IEEE/CVF Conference on Computer Vision
  and Pattern Recognition}, pages 12709--12720, 2024.

\bibitem[Guo et~al.(2026)Guo, Wang, Liu, and Zhong]{guo2026opendpr}
Qi Guo, Jue Wang, Yinhe Liu, and Yanfei Zhong.
\newblock {OpenDPR}: Open-vocabulary change detection via vision-centric
  diffusion-guided prototype retrieval for remote sensing imagery.
\newblock In \emph{Proceedings of the IEEE/CVF Conference on Computer Vision
  and Pattern Recognition}, pages 20399--20409, 2026.

\bibitem[Gupta et~al.(2019)Gupta, Goodman, Patel, Hosfelt, Sajeev, Heim, Doshi,
  Lucas, Choset, and Gaston]{gupta2019xbd}
Ritwik Gupta, Bryce Goodman, Nirav Patel, Ricky Hosfelt, Sandra Sajeev, Eric
  Heim, Jigar Doshi, Keane Lucas, Howie Choset, and Matthew Gaston.
\newblock Creating {xBD}: A dataset for assessing building damage from
  satellite imagery.
\newblock In \emph{Proceedings of the IEEE/CVF Conference on Computer Vision
  and Pattern Recognition Workshops}, pages 10--17, 2019.

\bibitem[Hu et~al.(2022)Hu, Shen, Wallis, Allen-Zhu, Li, Wang, Wang, and
  Chen]{hu2022lora}
Edward~J. Hu, Yelong Shen, Phillip Wallis, Zeyuan Allen-Zhu, Yuanzhi Li, Shean
  Wang, Lu Wang, and Weizhu Chen.
\newblock {LoRA}: Low-rank adaptation of large language models.
\newblock In \emph{International Conference on Learning Representations}, 2022.

\bibitem[Jakubik et~al.(2025)Jakubik, Yang, Blumenstiel, Scheurer, Sedona,
  Maurogiovanni, Bosmans, Dionelis, Marsocci, Kopp, Ramachandran, Fraccaro,
  Brunschwiler, Cavallaro, Bernabe-Moreno, and Longepe]{jakubik2025terramind}
Johannes Jakubik, Felix Yang, Benedikt Blumenstiel, Erik Scheurer, Rocco
  Sedona, Stefano Maurogiovanni, Jente Bosmans, Nikolaos Dionelis, Valerio
  Marsocci, Niklas Kopp, Rahul Ramachandran, Paolo Fraccaro, Thomas
  Brunschwiler, Gabriele Cavallaro, Juan Bernabe-Moreno, and Nicolas Longepe.
\newblock {TerraMind}: Large-scale generative multimodality for earth
  observation.
\newblock In \emph{Proceedings of the IEEE/CVF International Conference on
  Computer Vision}, pages 7383--7394, 2025.

\bibitem[Kim et~al.(2025)Kim, Shin, Hong, Yoon, Arnab, Seo, Hong, and
  Kim]{kim2025seg4diff}
Chaehyun Kim, Heeseong Shin, Eunbeen Hong, Heeji Yoon, Anurag Arnab,
  Paul~Hongsuck Seo, Sunghwan Hong, and Seungryong Kim.
\newblock {Seg4Diff}: Unveiling open-vocabulary semantic segmentation in
  text-to-image diffusion transformers.
\newblock In \emph{Advances in Neural Information Processing Systems}, pages
  71685--71724, 2025.

\bibitem[Korkmaz et~al.(2026)Korkmaz, Paranjape, de~Melo, and
  Patel]{korkmaz2026rcd}
Yilmaz Korkmaz, Jay~N. Paranjape, Celso~M. de Melo, and Vishal~M. Patel.
\newblock Referring change detection in remote sensing imagery.
\newblock In \emph{Proceedings of the IEEE/CVF Winter Conference on
  Applications of Computer Vision}, pages 106--116, 2026.

\bibitem[Lee et~al.(2025)Lee, Jung, Lee, and Lee]{lee2025semanticdraw}
Jaerin Lee, Daniel~Sungho Jung, Kanggeon Lee, and Kyoung~Mu Lee.
\newblock {SemanticDraw}: Towards real-time interactive content creation from
  image diffusion models.
\newblock In \emph{Proceedings of the IEEE/CVF Conference on Computer Vision
  and Pattern Recognition}, pages 13021--13030, 2025.

\bibitem[Li et~al.(2026{\natexlab{a}})Li, Dong, Zhang, Zhao, Sun, and
  Gao]{li2026rsktseg}
Bingyu Li, Haocheng Dong, Da Zhang, Zhiyuan Zhao, Hao Sun, and Junyu Gao.
\newblock Exploring efficient open-vocabulary segmentation in the remote
  sensing.
\newblock In \emph{Proceedings of the AAAI Conference on Artificial
  Intelligence}, pages 5982--5991, 2026{\natexlab{a}}.

\bibitem[Li et~al.(2025{\natexlab{a}})Li, Zhang, Wang, Li, and
  Wu]{li2025seg2any}
Danfeng Li, Hui Zhang, Sheng Wang, Jiacheng Li, and Zuxuan Wu.
\newblock {Seg2Any}: Open-set segmentation-mask-to-image generation with
  precise shape and semantic control.
\newblock In \emph{Advances in Neural Information Processing Systems},
  2025{\natexlab{a}}.

\bibitem[Li et~al.(2026{\natexlab{b}})Li, Wang, Xiao, and
  Yang]{li2026perspectives}
Deren Li, Mi Wang, Jing Xiao, and Bo Yang.
\newblock Perspectives on spatio-temporal intelligence.
\newblock \emph{ISPRS Journal of Photogrammetry and Remote Sensing},
  232:\penalty0 305--318, 2026{\natexlab{b}}.

\bibitem[Li et~al.(2025{\natexlab{b}})Li, Liu, Cao, Bai, Zhou, Meng, and
  Wang]{li2025segearth}
Kaiyu Li, Ruixun Liu, Xiangyong Cao, Xueru Bai, Feng Zhou, Deyu Meng, and Zhi
  Wang.
\newblock {SegEarth-OV}: Towards training-free open-vocabulary segmentation for
  remote sensing images.
\newblock In \emph{Proceedings of the IEEE/CVF Conference on Computer Vision
  and Pattern Recognition}, pages 10545--10556, 2025{\natexlab{b}}.

\bibitem[Li et~al.(2026{\natexlab{c}})Li, Cao, Deng, Pang, Xin, Qiao, Gong,
  Meng, and Wang]{li2026dynamicearth}
Kaiyu Li, Xiangyong Cao, Yupeng Deng, Chao Pang, Zepeng Xin, Hui Qiao, Tieliang
  Gong, Deyu Meng, and Zhi Wang.
\newblock {DynamicEarth}: How far are we from open-vocabulary change detection?
\newblock In \emph{Proceedings of the AAAI Conference on Artificial
  Intelligence}, pages 6279--6287, 2026{\natexlab{c}}.

\bibitem[Liu et~al.(2025)Liu, Chen, Zhao, Zou, and Shi]{liu2025text2earth}
Chenyang Liu, Keyan Chen, Rui Zhao, Zhengxia Zou, and Zhenwei Shi.
\newblock {Text2Earth}: Unlocking text-driven remote sensing image generation
  with a global-scale dataset and a foundation model.
\newblock \emph{IEEE Geoscience and Remote Sensing Magazine}, 13\penalty0
  (3):\penalty0 238--259, 2025.

\bibitem[Liu and Lian(2024)]{liu2024rsunivlm}
Xu Liu and Zhouhui Lian.
\newblock {RSUniVLM}: A unified vision language model for remote sensing via
  granularity-oriented mixture of experts.
\newblock \emph{arXiv preprint arXiv:2412.05679}, 2024.

\bibitem[Luo et~al.(2023)Luo, Dunlap, Park, Holynski, and
  Darrell]{luo2023diffusionhyperfeatures}
Grace Luo, Lisa Dunlap, Dong~Huk Park, Aleksander Holynski, and Trevor Darrell.
\newblock Diffusion hyperfeatures: Searching through time and space for
  semantic correspondence.
\newblock In \emph{Advances in Neural Information Processing Systems}, 2023.

\bibitem[Lyu et~al.(2020)Lyu, Vosselman, Xia, Yilmaz, and Yang]{lyu2020uavid}
Ye Lyu, George Vosselman, Gui-Song Xia, Alper Yilmaz, and Michael~Ying Yang.
\newblock {UAVid}: A semantic segmentation dataset for {UAV} imagery.
\newblock \emph{ISPRS journal of photogrammetry and remote sensing},
  165:\penalty0 108--119, 2020.

\bibitem[{Meituan LongCat Team} et~al.(2025){Meituan LongCat Team}, Ma, Tan,
  Huang, Wu, He, Gao, Xiao, Wei, Ma, Cai, Guan, and
  Hu]{meituan2025longcatimage}
{Meituan LongCat Team}, Hanghang Ma, Haoxian Tan, Jiale Huang, Junqiang Wu,
  Jun-Yan He, Lishuai Gao, Songlin Xiao, Xiaoming Wei, Xiaoqi Ma, Xunliang Cai,
  Yayong Guan, and Jie Hu.
\newblock {LongCat-Image} technical report.
\newblock \emph{arXiv preprint arXiv:2512.07584}, 2025.

\bibitem[Pan et~al.(2025)Pan, Lei, Fu, Li, Liu, Sun, He, Peng, Huang, and
  Zhao]{pan2025earthsynth}
Jiancheng Pan, Shiye Lei, Yuqian Fu, Jiahao Li, Yanxing Liu, Yuze Sun, Xiao He,
  Long Peng, Xiaomeng Huang, and Bo Zhao.
\newblock {EarthSynth}: Generating informative earth observation with diffusion
  models, 2025.

\bibitem[Peebles and Xie(2023)]{peebles2023scalable}
William Peebles and Saining Xie.
\newblock Scalable diffusion models with transformers.
\newblock In \emph{Proceedings of the IEEE/CVF international conference on
  computer vision}, pages 4195--4205, 2023.

\bibitem[Qi et~al.(2024)Qi, Yang, Guo, Xu, Du, Jampani, and Yang]{qi2024unigs}
Lu Qi, Lehan Yang, Weidong Guo, Yu Xu, Bo Du, Varun Jampani, and Ming-Hsuan
  Yang.
\newblock {UniGS}: Unified representation for image generation and
  segmentation.
\newblock In \emph{Proceedings of the IEEE/CVF Conference on Computer Vision
  and Pattern Recognition}, pages 6305--6315, 2024.

\bibitem[Shen et~al.(2021)Shen, Lu, Chen, Wei, Xie, Yue, Chen, Lv, and
  Jiang]{shen2021s2looking}
Li Shen, Yao Lu, Hao Chen, Hao Wei, Donghai Xie, Jiabao Yue, Rui Chen, Shouye
  Lv, and Bitao Jiang.
\newblock {S2Looking}: A satellite side-looking dataset for building change
  detection.
\newblock \emph{Remote Sensing}, 13\penalty0 (24):\penalty0 5094, 2021.

\bibitem[Sim{\'e}oni et~al.(2025)Sim{\'e}oni, Vo, Seitzer, Baldassarre, Oquab,
  Jose, Khalidov, Szafraniec, Yi, Ramamonjisoa, Massa, Haziza, Wehrstedt, Wang,
  Darcet, Moutakanni, Sentana, Roberts, Vedaldi, Tolan, Brandt, Couprie,
  Mairal, J{\'e}gou, Labatut, and Bojanowski]{simeoni2025dinov3}
Oriane Sim{\'e}oni, Huy~V. Vo, Maximilian Seitzer, Federico Baldassarre, Maxime
  Oquab, Cijo Jose, Vasil Khalidov, Marc Szafraniec, Seungeun Yi, Micha{\"e}l
  Ramamonjisoa, Francisco Massa, Daniel Haziza, Luca Wehrstedt, Jianyuan Wang,
  Timoth{\'e}e Darcet, Th{\'e}o Moutakanni, Leonel Sentana, Claire Roberts,
  Andrea Vedaldi, Jamie Tolan, John Brandt, Camille Couprie, Julien Mairal,
  Herv{\'e} J{\'e}gou, Patrick Labatut, and Piotr Bojanowski.
\newblock {DINOv3}, 2025.

\bibitem[Tang et~al.(2024)Tang, Cao, Hou, Jiang, Liu, and Meng]{tang2024crs}
Datao Tang, Xiangyong Cao, Xingsong Hou, Zhongyuan Jiang, Junmin Liu, and Deyu
  Meng.
\newblock {CRS-Diff}: Controllable remote sensing image generation with
  diffusion model.
\newblock \emph{IEEE Transactions on Geoscience and Remote Sensing},
  62:\penalty0 1--14, 2024.

\bibitem[Wang et~al.(2026{\natexlab{a}})Wang, Hu, Guo, Li, and
  Tao]{wang2026idgbr}
Hao Wang, Keyan Hu, Xin Guo, Haifeng Li, and Chao Tao.
\newblock A gift from the integration of discriminative and diffusion-based
  generative learning: Boundary refinement remote sensing semantic
  segmentation.
\newblock \emph{IEEE Transactions on Pattern Analysis and Machine
  Intelligence}, 48\penalty0 (5):\penalty0 5892--5909, 2026{\natexlab{a}}.

\bibitem[Wang et~al.(2021)Wang, Zheng, Ma, Lu, and Zhong]{wang2021loveda}
Junjue Wang, Zhuo Zheng, Ailong Ma, Xiaoyan Lu, and Yanfei Zhong.
\newblock {LoveDA}: A remote sensing land-cover dataset for domain adaptive
  semantic segmentation.
\newblock In \emph{Proceedings of the Neural Information Processing Systems
  Track on Datasets and Benchmarks}, 2021.

\bibitem[Wang et~al.(2026{\natexlab{b}})Wang, Lin, Sun, Liu, Nie, Li, Liao, and
  Chu]{wang2026fe2e}
Jiyuan Wang, Chunyu Lin, Lei Sun, Rongying Liu, Lang Nie, Mingxing Li, Kang
  Liao, and Xiangxiang Chu.
\newblock {FE2E}: From editor to dense geometry estimator.
\newblock In \emph{Proceedings of the IEEE/CVF Conference on Computer Vision
  and Pattern Recognition}, pages 19844--19853, 2026{\natexlab{b}}.

\bibitem[Wijenayake et~al.(2026)Wijenayake, Wasalathilake, Godaliyadda, Herath,
  Ekanayake, and Patel]{wijenayake2026syntheticgen}
Buddhi Wijenayake, Nichula Wasalathilake, Roshan Godaliyadda, Vijitha Herath,
  Parakrama Ekanayake, and Vishal~M. Patel.
\newblock Mitigating long-tail bias via prompt-controlled diffusion
  augmentation, 2026.

\bibitem[Xiao et~al.(2025)Xiao, Wang, Zhou, Yuan, Xing, Yan, Li, Wang, Huang,
  and Liu]{xiao2025omnigen}
Shitao Xiao, Yueze Wang, Junjie Zhou, Huaying Yuan, Xingrun Xing, Ruiran Yan,
  Chaofan Li, Shuting Wang, Tiejun Huang, and Zheng Liu.
\newblock {OmniGen}: Unified image generation.
\newblock In \emph{Proceedings of the IEEE/CVF Conference on Computer Vision
  and Pattern Recognition}, pages 13294--13304, 2025.

\bibitem[Xue et~al.(2023)Xue, Huang, Sun, Song, and Zhang]{xue2023freestylenet}
Han Xue, Zhiwu Huang, Qianru Sun, Li Song, and Wenjun Zhang.
\newblock Freestyle layout-to-image synthesis.
\newblock In \emph{Proceedings of the IEEE/CVF Conference on Computer Vision
  and Pattern Recognition}, pages 14256--14266, 2023.

\bibitem[Yang et~al.(2025)Yang, Li, Yang, Zhang, Hui, Zheng, Yu, Gao, Huang,
  Lv, et~al.]{yang2025qwen3}
An Yang, Anfeng Li, Baosong Yang, Beichen Zhang, Binyuan Hui, Bo Zheng, Bowen
  Yu, Chang Gao, Chengen Huang, Chenxu Lv, et~al.
\newblock Qwen3 technical report, 2025.

\bibitem[Yang et~al.(2026{\natexlab{a}})Yang, Geng, Ju, Tian, and
  Wang]{yang2026fdloss}
Jiawei Yang, Zhengyang Geng, Xuan Ju, Yonglong Tian, and Yue Wang.
\newblock Representation {Fr\'echet} loss for visual generation,
  2026{\natexlab{a}}.

\bibitem[Yang et~al.(2022)Yang, Xia, Liu, Du, Yang, Pelillo, and
  Zhang]{yang2020second}
Kunping Yang, Gui-Song Xia, Zicheng Liu, Bo Du, Wen Yang, Marcello Pelillo, and
  Liangpei Zhang.
\newblock Asymmetric siamese networks for semantic change detection in aerial
  images.
\newblock \emph{IEEE Transactions on Geoscience and Remote Sensing},
  60:\penalty0 1--18, 2022.

\bibitem[Yang et~al.(2026{\natexlab{b}})Yang, Zhang, Zhang, Zhang, Chen, Fu,
  and Dong]{yang2026task}
Yunkai Yang, Yudong Zhang, Kunquan Zhang, Jinxiao Zhang, Xinying Chen, Haohuan
  Fu, and Runmin Dong.
\newblock Task-oriented data synthesis and control-rectify sampling for remote
  sensing semantic segmentation.
\newblock In \emph{Proceedings of the IEEE/CVF Conference on Computer Vision
  and Pattern Recognition}, pages 42147--42157, 2026{\natexlab{b}}.

\bibitem[Yang et~al.(2026{\natexlab{c}})Yang, Zhuang, Cai, Ma, Bai, Yao, Zhang,
  Lin, and Wang]{yang2026genmask}
Yuhuan Yang, Xianwei Zhuang, Yuxuan Cai, Chaofan Ma, Shuai Bai, Jiangchao Yao,
  Ya Zhang, Junyang Lin, and Yanfeng Wang.
\newblock {GenMask}: Adapting {DiT} for segmentation via direct mask
  generation.
\newblock In \emph{Proceedings of the IEEE/CVF Conference on Computer Vision
  and Pattern Recognition}, pages 20455--20467, 2026{\natexlab{c}}.

\bibitem[Ye et~al.(2025)Ye, Zhuge, and Zhang]{ye2025ovrsiss}
Chengyang Ye, Yunzhi Zhuge, and Pingping Zhang.
\newblock Towards open-vocabulary remote sensing image semantic segmentation.
\newblock In \emph{Proceedings of the AAAI Conference on Artificial
  Intelligence}, pages 9436--9444, 2025.

\bibitem[Ye et~al.(2026)Ye, Ma, Yang, Yang, Yang, Gong, Yang, and
  Wang]{ye2025object}
Ziqi Ye, Shuran Ma, Jie Yang, Xiaoyi Yang, Yi Yang, Ziyang Gong, Xue Yang, and
  Haipeng Wang.
\newblock Object fidelity diffusion for remote sensing image generation.
\newblock In \emph{International Conference on Learning Representations}, 2026.

\bibitem[Yu et~al.(2025{\natexlab{a}})Yu, Chow, Yue, Pan, Wu, Wan, Li, Tang,
  Zhang, and Zhuang]{yu2025anyedit}
Qifan Yu, Wei Chow, Zhongqi Yue, Kaihang Pan, Yang Wu, Xiaoyang Wan, Juncheng
  Li, Siliang Tang, Hanwang Zhang, and Yueting Zhuang.
\newblock {AnyEdit}: Mastering unified high-quality image editing for any idea.
\newblock In \emph{Proceedings of the Computer Vision and Pattern Recognition
  Conference}, pages 26125--26135, 2025{\natexlab{a}}.

\bibitem[Yu et~al.(2025{\natexlab{b}})Yu, Liu, Liu, Shi, and
  Zou]{yu2024metaearth}
Zhiping Yu, Chenyang Liu, Liqin Liu, Zhenwei Shi, and Zhengxia Zou.
\newblock {MetaEarth}: A generative foundation model for global-scale remote
  sensing image generation.
\newblock \emph{IEEE Transactions on Pattern Analysis and Machine
  Intelligence}, 47\penalty0 (3):\penalty0 1764--1781, 2025{\natexlab{b}}.

\bibitem[Zang et~al.(2025)Zang, Yang, Wang, Zhao, Yi, and
  Zhong]{zang2025changediff}
Qi Zang, Jiayi Yang, Shuang Wang, Dong Zhao, Wenjun Yi, and Zhun Zhong.
\newblock {ChangeDiff}: A multi-temporal change detection data generator with
  flexible text prompts via diffusion model.
\newblock In \emph{Proceedings of the AAAI Conference on Artificial
  Intelligence}, 2025.

\bibitem[Zhang et~al.(2023)Zhang, Rao, and Agrawala]{zhang2023adding}
Lvmin Zhang, Anyi Rao, and Maneesh Agrawala.
\newblock Adding conditional control to text-to-image diffusion models.
\newblock In \emph{Proceedings of the IEEE/CVF international conference on
  computer vision}, pages 3836--3847, 2023.

\bibitem[Zhao et~al.(2024)Zhao, Ma, Chen, Si, Wu, An, Yu, Zhang, Li, and
  Chang]{zhao2024ultraedit}
Haozhe Zhao, Xiaojian Ma, Liang Chen, Shuzheng Si, Rujie Wu, Kaikai An, Peiyu
  Yu, Minjia Zhang, Qing Li, and Baobao Chang.
\newblock {UltraEdit}: Instruction-based fine-grained image editing at scale,
  2024.

\bibitem[Zheng et~al.(2023)Zheng, Zhong, Wang, Ma, and
  Zhang]{zheng2023farseg++}
Zhuo Zheng, Yanfei Zhong, Junjue Wang, Ailong Ma, and Liangpei Zhang.
\newblock {FarSeg++}: Foreground-aware relation network for geospatial object
  segmentation in high spatial resolution remote sensing imagery.
\newblock \emph{IEEE Transactions on Pattern Analysis and Machine
  Intelligence}, 45\penalty0 (11):\penalty0 13715--13729, 2023.

\bibitem[Zheng et~al.(2025)Zheng, Ermon, Kim, Zhang, and
  Zhong]{zheng2024changen2}
Zhuo Zheng, Stefano Ermon, Dongjun Kim, Liangpei Zhang, and Yanfei Zhong.
\newblock Changen2: Multi-temporal remote sensing generative change foundation
  model.
\newblock \emph{IEEE Transactions on Pattern Analysis and Machine
  Intelligence}, 47\penalty0 (2):\penalty0 725--741, 2025.

\bibitem[Zhou et~al.(2016)Zhou, Khosla, Lapedriza, Oliva, and
  Torralba]{zhou2016cam}
Bolei Zhou, Aditya Khosla, Agata Lapedriza, Aude Oliva, and Antonio Torralba.
\newblock Learning deep features for discriminative localization.
\newblock In \emph{Proceedings of the IEEE Conference on Computer Vision and
  Pattern Recognition}, pages 2921--2929, 2016.

\bibitem[Zhou et~al.(2025)Zhou, Hu, Fang, and Rui]{zhou2025schanger}
Ziyu Zhou, Keyan Hu, Yutian Fang, and Xiaoping Rui.
\newblock {SChanger}: Change detection from a semantic change and spatial
  consistency perspective.
\newblock \emph{IEEE Journal of Selected Topics in Applied Earth Observations
  and Remote Sensing}, 18:\penalty0 10186--10203, 2025.

\bibitem[Zhu et~al.(2026)Zhu, Jin, Liao, Xiao, Zhu, Yu, and Dai]{zhu2026vip}
Hao Zhu, Shuo Jin, Wenbin Liao, Jiayu Xiao, Yan Zhu, Siyue Yu, and Feng Dai.
\newblock {VIP}: Visual-guided prompt evolution for efficient dense
  vision-language inference.
\newblock In \emph{Proceedings of the International Conference on Machine
  Learning}, 2026.

\bibitem[Zhu et~al.(2017)Zhu, Park, Isola, and Efros]{zhu2017unpaired}
Jun-Yan Zhu, Taesung Park, Phillip Isola, and Alexei~A. Efros.
\newblock Unpaired image-to-image translation using cycle-consistent
  adversarial networks.
\newblock In \emph{Proceedings of the IEEE International Conference on Computer
  Vision}, pages 2223--2232, 2017.

\bibitem[Zhu et~al.(2021)Zhu, Zhang, Wang, Zhong, Guan, Lu, Zhang, and
  Li]{zhu2021chn6}
Qiqi Zhu, Yanan Zhang, Lizeng Wang, Yanfei Zhong, Qingfeng Guan, Xiaoyan Lu,
  Liangpei Zhang, and Deren Li.
\newblock A global context-aware and batch-independent network for road
  extraction from {VHR} satellite imagery.
\newblock \emph{ISPRS Journal of Photogrammetry and Remote Sensing},
  175:\penalty0 353--365, 2021.

\end{thebibliography}

}


\clearpage
{\small
\begin{thebibliography}{41}
\providecommand{\natexlab}[1]{#1}
\providecommand{\url}[1]{\texttt{#1}}
\expandafter\ifx\csname urlstyle\endcsname\relax
  \providecommand{\doi}[1]{doi: #1}\else
  \providecommand{\doi}{doi: \begingroup \urlstyle{rm}\Url}\fi

\bibitem[{Airbus}(2018)]{airbus2018ship}
{Airbus}.
\newblock {Airbus Ship Detection Challenge}.
\newblock \url{https://www.kaggle.com/competitions/airbus-ship-detection},
  2018.
\newblock Kaggle competition. Accessed: 2026-07-09.

\bibitem[Alchimowicz(2022)]{alchimowicz2022semanticsegmentation}
Jedrzej Alchimowicz.
\newblock {semantic\_segmentation\_satellite\_imagery}, 2022.

\bibitem[{Black Forest Labs}(2025)]{blackforestlabs2025flux2}
{Black Forest Labs}.
\newblock {FLUX.2}: Next generation image generation.
\newblock \url{https://bfl.ai/models/flux-2}, 2025.
\newblock Accessed: 2026-07-10.

\bibitem[Chen and Shi(2020)]{chen2020levircd}
Hao Chen and Zhenwei Shi.
\newblock A spatial-temporal attention-based method and a new dataset for
  remote sensing image change detection.
\newblock \emph{Remote Sensing}, 12\penalty0 (10):\penalty0 1662, 2020.

\bibitem[Demir et~al.(2018)Demir, Koperski, Lindenbaum, Pang, Huang, Basu,
  Hughes, Tuia, and Raskar]{demir2018deepglobe}
Ilke Demir, Krzysztof Koperski, David Lindenbaum, Guan Pang, Jing Huang, Saikat
  Basu, Forest Hughes, Devis Tuia, and Ramesh Raskar.
\newblock {DeepGlobe} 2018: A challenge to parse the earth through satellite
  images.
\newblock In \emph{Proceedings of the IEEE conference on computer vision and
  pattern recognition workshops}, pages 172--181, 2018.

\bibitem[Dong et~al.(2024)Dong, Sun, Liu, Zuo, and Gu]{dong2024cross}
Zhe Dong, Yuzhe Sun, Tianzhu Liu, Wangmeng Zuo, and Yanfeng Gu.
\newblock Cross-modal bidirectional interaction model for referring remote
  sensing image segmentation, 2024.

\bibitem[Garioud et~al.(2022)Garioud, Peillet, Bookjans, Giordano, and
  Wattrelos]{garioud2022flair1}
Anatol Garioud, St{\'e}phane Peillet, Eva Bookjans, S{\'e}bastien Giordano, and
  Boris Wattrelos.
\newblock {FLAIR} \#1: Semantic segmentation and domain adaptation dataset,
  2022.

\bibitem[Guo et~al.(2025)Guo, Yang, Zhang, Huang, Ning, Han, Zhang, and
  Hao]{guo2025hrmsscd}
P. Guo, S. Yang, H. Zhang, X. Huang, X. Ning, Y. Han, R. Zhang, and M. Hao.
\newblock {HRMS-SCD}: A high-resolution multi-scene satellite imagery dataset
  for comprehensive land-cover semantic change detection.
\newblock \emph{ISPRS Annals of the Photogrammetry, Remote Sensing and Spatial
  Information Sciences}, X-G-2025:\penalty0 323--331, 2025.

\bibitem[Gupta et~al.(2019)Gupta, Goodman, Patel, Hosfelt, Sajeev, Heim, Doshi,
  Lucas, Choset, and Gaston]{gupta2019xbd}
Ritwik Gupta, Bryce Goodman, Nirav Patel, Ricky Hosfelt, Sandra Sajeev, Eric
  Heim, Jigar Doshi, Keane Lucas, Howie Choset, and Matthew Gaston.
\newblock Creating {xBD}: A dataset for assessing building damage from
  satellite imagery.
\newblock In \emph{Proceedings of the IEEE/CVF Conference on Computer Vision
  and Pattern Recognition Workshops}, pages 10--17, 2019.

\bibitem[He et~al.(2022)He, Chen, Xie, Li, Doll{\'a}r, and
  Girshick]{he2022masked}
Kaiming He, Xinlei Chen, Saining Xie, Yanghao Li, Piotr Doll{\'a}r, and Ross
  Girshick.
\newblock Masked autoencoders are scalable vision learners.
\newblock In \emph{Proceedings of the IEEE/CVF conference on computer vision
  and pattern recognition}, pages 16000--16009, 2022.

\bibitem[Hu et~al.(2022)Hu, Shen, Wallis, Allen-Zhu, Li, Wang, Wang, and
  Chen]{hu2022lora}
Edward~J. Hu, Yelong Shen, Phillip Wallis, Zeyuan Allen-Zhu, Yuanzhi Li, Shean
  Wang, Lu Wang, and Weizhu Chen.
\newblock {LoRA}: Low-rank adaptation of large language models.
\newblock In \emph{International Conference on Learning Representations}, 2022.

\bibitem[Jiang et~al.(2021)Jiang, Yao, Lu, Qin, Liu, Liu, and
  Zhou]{jiang2021multi}
Hou Jiang, Ling Yao, Ning Lu, Jun Qin, Tang Liu, Yujun Liu, and Chenghu Zhou.
\newblock Multi-resolution dataset for photovoltaic panel segmentation from
  satellite and aerial imagery.
\newblock \emph{Earth System Science Data}, 13\penalty0 (11):\penalty0
  5389--5401, 2021.

\bibitem[Li et~al.(2026)Li, Cao, Deng, Pang, Xin, Qiao, Gong, Meng, and
  Wang]{li2026dynamicearth}
Kaiyu Li, Xiangyong Cao, Yupeng Deng, Chao Pang, Zepeng Xin, Hui Qiao, Tieliang
  Gong, Deyu Meng, and Zhi Wang.
\newblock {DynamicEarth}: How far are we from open-vocabulary change detection?
\newblock In \emph{Proceedings of the AAAI Conference on Artificial
  Intelligence}, pages 6279--6287, 2026.

\bibitem[Liu et~al.(2022)Liu, Zhao, Chen, Zou, and Shi]{liu2022levircc}
Chenyang Liu, Rui Zhao, Hao Chen, Zhengxia Zou, and Zhenwei Shi.
\newblock Remote sensing image change captioning with dual-branch transformers:
  A new method and a large scale dataset.
\newblock \emph{IEEE Transactions on Geoscience and Remote Sensing},
  60:\penalty0 1--20, 2022.

\bibitem[Liu et~al.(2024)Liu, Chen, Zhang, Qi, Zou, and
  Shi]{liu2024changeagent}
Chenyang Liu, Keyan Chen, Haotian Zhang, Zipeng Qi, Zhengxia Zou, and Zhenwei
  Shi.
\newblock {Change-Agent}: Toward interactive comprehensive remote sensing
  change interpretation and analysis.
\newblock \emph{IEEE Transactions on Geoscience and Remote Sensing}, 2024.

\bibitem[Liu and Lian(2024)]{liu2024rsunivlm}
Xu Liu and Zhouhui Lian.
\newblock {RSUniVLM}: A unified vision language model for remote sensing via
  granularity-oriented mixture of experts.
\newblock \emph{arXiv preprint arXiv:2412.05679}, 2024.

\bibitem[Lu et~al.(2021)Lu, Zhong, Zheng, and Zhang]{lu2021gamsnet}
Xiaoyan Lu, Yanfei Zhong, Zhuo Zheng, and Liangpei Zhang.
\newblock {GAMSNet}: Globally aware road detection network with multi-scale
  residual learning.
\newblock \emph{ISPRS Journal of Photogrammetry and Remote Sensing},
  175:\penalty0 340--352, 2021.

\bibitem[Luo et~al.(2023)Luo, Ji, and Wei]{luo2023diverse}
Muying Luo, Shunping Ji, and Shiqing Wei.
\newblock A diverse large-scale building dataset and a novel plug-and-play
  domain generalization method for building extraction.
\newblock \emph{IEEE Journal of Selected Topics in Applied Earth Observations
  and Remote Sensing}, 16:\penalty0 4122--4138, 2023.

\bibitem[Lyu et~al.(2020)Lyu, Vosselman, Xia, Yilmaz, and Yang]{lyu2020uavid}
Ye Lyu, George Vosselman, Gui-Song Xia, Alper Yilmaz, and Michael~Ying Yang.
\newblock {UAVid}: A semantic segmentation dataset for {UAV} imagery.
\newblock \emph{ISPRS journal of photogrammetry and remote sensing},
  165:\penalty0 108--119, 2020.

\bibitem[Moubane(2026)]{moubane2026fotbcd}
Abdelrrahman Moubane.
\newblock {FOTBCD}: A large-scale building change detection benchmark from
  french orthophotos and topographic data, 2026.

\bibitem[Oquab et~al.(2024)Oquab, Darcet, Moutakanni, Vo, Szafraniec, Khalidov,
  Fernandez, Haziza, Massa, El-Nouby, et~al.]{oquab2023dinov2}
Maxime Oquab, Timoth{\'e}e Darcet, Th{\'e}o Moutakanni, Huy Vo, Marc
  Szafraniec, Vasil Khalidov, Pierre Fernandez, Daniel Haziza, Francisco Massa,
  Alaaeldin El-Nouby, et~al.
\newblock {DINOv2}: Learning robust visual features without supervision.
\newblock \emph{Transactions on Machine Learning Research}, 2024.

\bibitem[Radford et~al.(2021)Radford, Kim, Hallacy, Ramesh, Goh, Agarwal,
  Sastry, Askell, Mishkin, Clark, et~al.]{radford2021learning}
Alec Radford, Jong~Wook Kim, Chris Hallacy, Aditya Ramesh, Gabriel Goh,
  Sandhini Agarwal, Girish Sastry, Amanda Askell, Pamela Mishkin, Jack Clark,
  et~al.
\newblock Learning transferable visual models from natural language
  supervision.
\newblock In \emph{International conference on machine learning}, pages
  8748--8763. PmLR, 2021.

\bibitem[Shen et~al.(2021)Shen, Lu, Chen, Wei, Xie, Yue, Chen, Lv, and
  Jiang]{shen2021s2looking}
Li Shen, Yao Lu, Hao Chen, Hao Wei, Donghai Xie, Jiabao Yue, Rui Chen, Shouye
  Lv, and Bitao Jiang.
\newblock {S2Looking}: A satellite side-looking dataset for building change
  detection.
\newblock \emph{Remote Sensing}, 13\penalty0 (24):\penalty0 5094, 2021.

\bibitem[Shi et~al.(2023{\natexlab{a}})Shi, He, Liu, Liu, and
  Xue]{shi2023globe230k}
Qian Shi, Da He, Zhengyu Liu, Xiaoping Liu, and Jingqian Xue.
\newblock {Globe230k}: A benchmark dense-pixel annotation dataset for global
  land cover mapping.
\newblock \emph{Journal of Remote Sensing}, 3:\penalty0 0078,
  2023{\natexlab{a}}.

\bibitem[Shi et~al.(2023{\natexlab{b}})Shi, Zhong, Liu, Wang, Wan, Zhao, Lv,
  Zhang, and Li]{shi2023multi}
Sunan Shi, Yanfei Zhong, Yinhe Liu, Jue Wang, Yuting Wan, Ji Zhao, Pengyuan Lv,
  Liangpei Zhang, and Deren Li.
\newblock Multi-temporal urban semantic understanding based on {GF-2} remote
  sensing imagery: from tri-temporal datasets to multi-task mapping.
\newblock \emph{International Journal of Digital Earth}, 16\penalty0
  (1):\penalty0 3321--3347, 2023{\natexlab{b}}.

\bibitem[Sim{\'e}oni et~al.(2025)Sim{\'e}oni, Vo, Seitzer, Baldassarre, Oquab,
  Jose, Khalidov, Szafraniec, Yi, Ramamonjisoa, Massa, Haziza, Wehrstedt, Wang,
  Darcet, Moutakanni, Sentana, Roberts, Vedaldi, Tolan, Brandt, Couprie,
  Mairal, J{\'e}gou, Labatut, and Bojanowski]{simeoni2025dinov3}
Oriane Sim{\'e}oni, Huy~V. Vo, Maximilian Seitzer, Federico Baldassarre, Maxime
  Oquab, Cijo Jose, Vasil Khalidov, Marc Szafraniec, Seungeun Yi, Micha{\"e}l
  Ramamonjisoa, Francisco Massa, Daniel Haziza, Luca Wehrstedt, Jianyuan Wang,
  Timoth{\'e}e Darcet, Th{\'e}o Moutakanni, Leonel Sentana, Claire Roberts,
  Andrea Vedaldi, Jamie Tolan, John Brandt, Camille Couprie, Julien Mairal,
  Herv{\'e} J{\'e}gou, Patrick Labatut, and Piotr Bojanowski.
\newblock {DINOv3}, 2025.

\bibitem[Tao et~al.(2025)Tao, Zhong, Mu, Du, and Wu]{tao2025large}
Chao Tao, Dandan Zhong, Weiliang Mu, Zhuofei Du, and Haiyang Wu.
\newblock A large-scale image--text dataset benchmark for farmland
  segmentation.
\newblock \emph{Earth System Science Data}, 17\penalty0 (9):\penalty0
  4835--4864, 2025.

\bibitem[Tian et~al.(2022)Tian, Zhong, Zheng, Ma, Tan, and
  Zhang]{tian2022large}
Shiqi Tian, Yanfei Zhong, Zhuo Zheng, Ailong Ma, Xicheng Tan, and Liangpei
  Zhang.
\newblock Large-scale deep learning based binary and semantic change detection
  in ultra high resolution remote sensing imagery: From benchmark datasets to
  urban application.
\newblock \emph{ISPRS Journal of Photogrammetry and Remote Sensing},
  193:\penalty0 164--186, 2022.

\bibitem[Tschannen et~al.(2025)Tschannen, Gritsenko, Wang, Naeem,
  Alabdulmohsin, Parthasarathy, Evans, Beyer, Xia, Mustafa, H{\'e}naff,
  Harmsen, Steiner, and Zhai]{tschannen2025siglip2}
Michael Tschannen, Alexey Gritsenko, Xiao Wang, Muhammad~Ferjad Naeem, Ibrahim
  Alabdulmohsin, Nikhil Parthasarathy, Talfan Evans, Lucas Beyer, Ye Xia, Basil
  Mustafa, Olivier H{\'e}naff, Jeremiah Harmsen, Andreas Steiner, and Xiaohua
  Zhai.
\newblock {SigLIP 2}: Multilingual vision-language encoders with improved
  semantic understanding, localization, and dense features, 2025.

\bibitem[Wang et~al.(2026)Wang, Hu, Guo, Li, and Tao]{wang2026idgbr}
Hao Wang, Keyan Hu, Xin Guo, Haifeng Li, and Chao Tao.
\newblock A gift from the integration of discriminative and diffusion-based
  generative learning: Boundary refinement remote sensing semantic
  segmentation.
\newblock \emph{IEEE Transactions on Pattern Analysis and Machine
  Intelligence}, 48\penalty0 (5):\penalty0 5892--5909, 2026.

\bibitem[Wang et~al.(2021)Wang, Zheng, Ma, Lu, and Zhong]{wang2021loveda}
Junjue Wang, Zhuo Zheng, Ailong Ma, Xiaoyan Lu, and Yanfei Zhong.
\newblock {LoveDA}: A remote sensing land-cover dataset for domain adaptive
  semantic segmentation.
\newblock In \emph{Proceedings of the Neural Information Processing Systems
  Track on Datasets and Benchmarks}, 2021.

\bibitem[Woo et~al.(2023)Woo, Debnath, Hu, Chen, Liu, Kweon, and
  Xie]{woo2023convnextv2}
Sanghyun Woo, Shoubhik Debnath, Ronghang Hu, Xinlei Chen, Zhuang Liu, In~So
  Kweon, and Saining Xie.
\newblock {ConvNeXt V2}: Co-designing and scaling {ConvNets} with masked
  autoencoders, 2023.

\bibitem[Xia et~al.(2023)Xia, Yokoya, Adriano, and
  Broni-Bediako]{xia2023openearthmap}
Junshi Xia, Naoto Yokoya, Bruno Adriano, and Clifford Broni-Bediako.
\newblock {OpenEarthMap}: A benchmark dataset for global high-resolution land
  cover mapping.
\newblock In \emph{Proceedings of the IEEE/CVF Winter Conference on
  Applications of Computer Vision}, pages 6254--6264, 2023.

\bibitem[Yang et~al.(2025)Yang, Li, Yang, Zhang, Hui, Zheng, Yu, Gao, Huang,
  Lv, et~al.]{yang2025qwen3}
An Yang, Anfeng Li, Baosong Yang, Beichen Zhang, Binyuan Hui, Bo Zheng, Bowen
  Yu, Chang Gao, Chengen Huang, Chenxu Lv, et~al.
\newblock Qwen3 technical report, 2025.

\bibitem[Yang et~al.(2026{\natexlab{a}})Yang, Geng, Ju, Tian, and
  Wang]{yang2026fdloss}
Jiawei Yang, Zhengyang Geng, Xuan Ju, Yonglong Tian, and Yue Wang.
\newblock Representation {Fr\'echet} loss for visual generation,
  2026{\natexlab{a}}.

\bibitem[Yang et~al.(2022)Yang, Xia, Liu, Du, Yang, Pelillo, and
  Zhang]{yang2020second}
Kunping Yang, Gui-Song Xia, Zicheng Liu, Bo Du, Wen Yang, Marcello Pelillo, and
  Liangpei Zhang.
\newblock Asymmetric siamese networks for semantic change detection in aerial
  images.
\newblock \emph{IEEE Transactions on Geoscience and Remote Sensing},
  60:\penalty0 1--18, 2022.

\bibitem[Yang et~al.(2026{\natexlab{b}})Yang, Zhuang, Cai, Ma, Bai, Yao, Zhang,
  Lin, and Wang]{yang2026genmask}
Yuhuan Yang, Xianwei Zhuang, Yuxuan Cai, Chaofan Ma, Shuai Bai, Jiangchao Yao,
  Ya Zhang, Junyang Lin, and Yanfeng Wang.
\newblock {GenMask}: Adapting {DiT} for segmentation via direct mask
  generation.
\newblock In \emph{Proceedings of the IEEE/CVF Conference on Computer Vision
  and Pattern Recognition}, pages 20455--20467, 2026{\natexlab{b}}.

\bibitem[Yuan et~al.(2024)Yuan, Lin, Zhang, Dong, Zhang, Chen, Zheng, Wang, and
  Fu]{yuan2024fusu}
Shuai Yuan, Guancong Lin, Lixian Zhang, Runmin Dong, Jinxiao Zhang, Shuang
  Chen, Juepeng Zheng, Jie Wang, and Haohuan Fu.
\newblock {FUSU}: A multi-temporal-source land use change segmentation dataset
  for fine-grained urban semantic understanding.
\newblock \emph{Advances in Neural Information Processing Systems},
  37:\penalty0 132417--132439, 2024.

\bibitem[Zhou et~al.(2023)Zhou, Wang, Ding, Liu, Weng, and
  Xiao]{zhou2023signet}
Yanpeng Zhou, Jinjie Wang, Jianli Ding, Bohua Liu, Nan Weng, and Hongzhi Xiao.
\newblock {SIGNet}: A siamese graph convolutional network for multi-class urban
  change detection.
\newblock \emph{Remote Sensing}, 15\penalty0 (9):\penalty0 2464, 2023.

\bibitem[Zhou et~al.(2026)Zhou, Ma, Wang, Chen, and Zhong]{zhou2026remote}
Yiheng Zhou, Ailong Ma, Junjue Wang, Zihang Chen, and Yanfei Zhong.
\newblock Remote sensing meta modal representation for missing modality land
  cover mapping: From {EarthMiss} dataset to {MetaRS} method.
\newblock \emph{Remote Sensing of Environment}, 333:\penalty0 115132, 2026.

\bibitem[Zhu et~al.(2021)Zhu, Zhang, Wang, Zhong, Guan, Lu, Zhang, and
  Li]{zhu2021chn6}
Qiqi Zhu, Yanan Zhang, Lizeng Wang, Yanfei Zhong, Qingfeng Guan, Xiaoyan Lu,
  Liangpei Zhang, and Deren Li.
\newblock A global context-aware and batch-independent network for road
  extraction from {VHR} satellite imagery.
\newblock \emph{ISPRS Journal of Photogrammetry and Remote Sensing},
  175:\penalty0 353--365, 2021.

\end{thebibliography}

}
\end{document}